\pdfoutput=1

\documentclass[10pt,twocolumn,letterpaper]{article}

\usepackage[pagenumbers]{cvpr}

\usepackage{microtype}

\usepackage{multirow}

\newcommand{\suppref}[1]{Appendix~\ref{#1}}

\newcommand{\nAblPairs}{144}
\newcommand{\nDatasets}{seven}

\newcommand{\nTestPairs}{144}
\newcommand{\nOmniOut}{106}
\newcommand{\nOmniFail}{38}

\newcommand{\OursHeld}{97}
\newcommand{\OursAch}{90}
\newcommand{\OursLoose}{98}
\newcommand{\TabOursBehaveH}{85}
\newcommand{\TabOursBehaveA}{63}
\newcommand{\TabOursOmomoH}{96}
\newcommand{\TabOursOmomoA}{89}
\newcommand{\TabOursHodomeH}{98}
\newcommand{\TabOursHodomeA}{95}
\newcommand{\TabOursHumotoH}{94}
\newcommand{\TabOursHumotoA}{86}
\newcommand{\TabOursImhdH}{91}
\newcommand{\TabOursImhdA}{43}
\newcommand{\TabOursParahomeH}{100}
\newcommand{\TabOursParahomeA}{92}
\newcommand{\TabOursTrumansH}{86}
\newcommand{\TabOursTrumansA}{77}
\newcommand{\GmrHeld}{16}
\newcommand{\GmrAch}{14}
\newcommand{\GmrLoose}{35}
\newcommand{\TabGmrBehaveH}{11}
\newcommand{\TabGmrBehaveA}{11}
\newcommand{\TabGmrOmomoH}{0}
\newcommand{\TabGmrOmomoA}{0}
\newcommand{\TabGmrHodomeH}{10}
\newcommand{\TabGmrHodomeA}{10}
\newcommand{\TabGmrHumotoH}{9}
\newcommand{\TabGmrHumotoA}{8}
\newcommand{\TabGmrImhdH}{11}
\newcommand{\TabGmrImhdA}{7}
\newcommand{\TabGmrParahomeH}{0}
\newcommand{\TabGmrParahomeA}{0}
\newcommand{\TabGmrTrumansH}{0}
\newcommand{\TabGmrTrumansA}{0}
\newcommand{\HoiHeld}{25}
\newcommand{\HoiAch}{23}
\newcommand{\HoiLoose}{59}
\newcommand{\TabHoiBehaveH}{4}
\newcommand{\TabHoiBehaveA}{0}
\newcommand{\TabHoiOmomoH}{0}
\newcommand{\TabHoiOmomoA}{0}
\newcommand{\TabHoiHodomeH}{21}
\newcommand{\TabHoiHodomeA}{17}
\newcommand{\TabHoiHumotoH}{36}
\newcommand{\TabHoiHumotoA}{35}
\newcommand{\TabHoiImhdH}{9}
\newcommand{\TabHoiImhdA}{7}
\newcommand{\TabHoiParahomeH}{0}
\newcommand{\TabHoiParahomeA}{0}
\newcommand{\TabHoiTrumansH}{7}
\newcommand{\TabHoiTrumansA}{7}
\newcommand{\OmniHeld}{16}
\newcommand{\OmniAch}{16}
\newcommand{\OmniLoose}{45}
\newcommand{\TabOmniBehaveH}{7}
\newcommand{\TabOmniBehaveA}{7}
\newcommand{\TabOmniOmomoH}{7}
\newcommand{\TabOmniOmomoA}{4}
\newcommand{\TabOmniHodomeH}{6}
\newcommand{\TabOmniHodomeA}{6}
\newcommand{\TabOmniHumotoH}{18}
\newcommand{\TabOmniHumotoA}{17}
\newcommand{\TabOmniImhdH}{0}
\newcommand{\TabOmniImhdA}{0}
\newcommand{\TabOmniParahomeH}{8}
\newcommand{\TabOmniParahomeA}{8}
\newcommand{\TabOmniTrumansH}{2}
\newcommand{\TabOmniTrumansA}{2}
\newcommand{\BaseHeldMax}{25}
\newcommand{\BaseLooseRange}{35--59}

\newcommand{\nEZeroPairs}{41}
\newcommand{\EZeroOursHeld}{98}
\newcommand{\EZeroOursAch}{94}
\newcommand{\EZeroBaseHeldMax}{28}
\newcommand{\nEZeroOmniFail}{9}
\newcommand{\EZeroOursLoose}{98}\newcommand{\EZeroGmrHeld}{22}\newcommand{\EZeroGmrAch}{19}\newcommand{\EZeroGmrLoose}{58}
\newcommand{\EZeroHoiHeld}{28}\newcommand{\EZeroHoiAch}{23}\newcommand{\EZeroHoiLoose}{62}
\newcommand{\EZeroOmniHeld}{18}\newcommand{\EZeroOmniAch}{18}\newcommand{\EZeroOmniLoose}{49}

\newcommand{\nAnnotators}{four}
\newcommand{\nRelations}{454}
\newcommand{\nScored}{200}
\newcommand{\nScoredInst}{368}\newcommand{\nScoredPairs}{130}
\newcommand{\KappaFunc}{0.82}
\newcommand{\KappaNec}{0.83}
\newcommand{\HumOursHeld}{98}
\newcommand{\HumOursAch}{94}
\newcommand{\HumGmrHeld}{17}
\newcommand{\HumGmrAch}{15}
\newcommand{\HumHoiHeld}{25}
\newcommand{\HumHoiAch}{19}
\newcommand{\HumOmniHeld}{13}
\newcommand{\HumOmniAch}{13}
\newcommand{\HumBaseHeldMax}{25}

\newcommand{\nAblOuterPairs}{57}\newcommand{\nAblFbkChanged}{33}
\newcommand{\AblFullH}{97}
\newcommand{\AblFullA}{90}
\newcommand{\AblSeedH}{97}
\newcommand{\AblSeedA}{91}
\newcommand{\AblSeedLost}{7}
\newcommand{\AblSeedGain}{8}
\newcommand{\AblNoFOneH}{87}
\newcommand{\AblNoFOneA}{83}
\newcommand{\AblNoFOneLost}{46}
\newcommand{\AblNoFOneGain}{5}
\newcommand{\AblGeomH}{85}
\newcommand{\AblGeomA}{79}
\newcommand{\AblGeomLost}{54}
\newcommand{\AblGeomGain}{4}
\newcommand{\AblNoFTwoH}{97}
\newcommand{\AblNoFTwoA}{90}
\newcommand{\AblNoFTwoLost}{5}
\newcommand{\AblNoFTwoGain}{1}
\newcommand{\AblNoFbkH}{96}
\newcommand{\AblNoFbkA}{89}
\newcommand{\AblNoFbkLost}{10}
\newcommand{\AblNoFbkGain}{2}
\newcommand{\AblFullSitA}{84}
\newcommand{\AblNoFOneSitA}{69}
\newcommand{\AblFullLieA}{100}
\newcommand{\AblNoFOneLieA}{82}

\newcommand{\AblRowFull}{97\,/\,90 & 98\,/\,84 & 100\,/\,100 & 96\,/\,86 & 88\,/\,70 & 100\,/\,100 & 100\,/\,100}
\newcommand{\AblRowSeed}{97\,/\,91 & 100\,/\,89 & 100\,/\,100 & 94\,/\,87 & 90\,/\,73 & 100\,/\,100 & 100\,/\,100}
\newcommand{\AblRowNoFOne}{87\,/\,83 & 73\,/\,69 & 100\,/\,100 & 89\,/\,83 & 80\,/\,65 & 82\,/\,82 & 100\,/\,100}
\newcommand{\AblRowGeom}{85\,/\,79 & 67\,/\,64 & 96\,/\,96 & 89\,/\,78 & 77\,/\,57 & 79\,/\,79 & 100\,/\,100}
\newcommand{\AblRowNoFTwo}{97\,/\,90 & 98\,/\,84 & 100\,/\,100 & 94\,/\,84 & 87\,/\,69 & 100\,/\,100 & 100\,/\,100}
\newcommand{\AblRowNoFbk}{96\,/\,89 & 98\,/\,82 & 100\,/\,100 & 94\,/\,86 & 86\,/\,64 & 100\,/\,100 & 100\,/\,100}

\newcommand{\nAblSubPairs}{61}\newcommand{\nAblFlipPairs}{19}\newcommand{\nAblFlipTask}{50}
\newcommand{\AblSubRefTask}{117}\newcommand{\AblSubVZeroTask}{116}
\newcommand{\AblVZeroLost}{3}\newcommand{\AblVZeroGain}{2}
\newcommand{\AblSubVZeroRowLost}{10}\newcommand{\AblSubVZeroRowGain}{6}
\newcommand{\AblFlipRefTask}{127}\newcommand{\AblFlipVZeroTask}{122}
\newcommand{\AblFlipRefSeeds}{43\,/\,42\,/\,42}\newcommand{\AblFlipVZeroSeeds}{42\,/\,38\,/\,42}
\newcommand{\AblFlipRefRowSeeds}{87\,/\,84\,/\,87}\newcommand{\AblFlipVZeroRowSeeds}{89\,/\,86\,/\,90}
\newcommand{\AblFlipRefRows}{25}\newcommand{\AblFlipVZeroRows}{21}
\newcommand{\AblFlipRefPairs}{1}\newcommand{\AblFlipRefClauses}{1}
\newcommand{\AblFlipVZeroPairs}{4}\newcommand{\AblFlipVZeroClauses}{4}
\newcommand{\AblFlipRefPairsSeven}{1}\newcommand{\AblFlipRefClausesSeven}{1}
\newcommand{\AblFlipVZeroPairsSeven}{5}\newcommand{\AblFlipVZeroClausesSeven}{4}
\newcommand{\AblFlipRefRange}{0.030}\newcommand{\AblFlipVZeroRange}{0.063}
\newcommand{\AblVZeroSweeps}{0.87}
\newcommand{\AblVFiveLost}{5}\newcommand{\AblVFiveGain}{3}
\newcommand{\AblSubVFiveTask}{115}
\newcommand{\AblSubVFiveRowLost}{15}\newcommand{\AblSubVFiveRowGain}{14}
\newcommand{\AblFlipVFiveTask}{119}
\newcommand{\AblFlipVFiveSeeds}{42\,/\,36\,/\,41}
\newcommand{\AblFlipVFiveRowSeeds}{89\,/\,77\,/\,88}
\newcommand{\AblFlipVFiveRows}{37}
\newcommand{\AblFlipVFivePairs}{5}\newcommand{\AblFlipVFiveClauses}{6}
\newcommand{\AblFlipVFivePairsSeven}{2}\newcommand{\AblFlipVFiveClausesSeven}{2}
\newcommand{\AblFlipVFiveRange}{0.085}
\newcommand{\AblVFiveSweeps}{1.17}\newcommand{\AblVFiveExtraSweeps}{17}

\newcommand{\nSensPairs}{20}\newcommand{\nSensParams}{24}
\newcommand{\nSensTask}{50}\newcommand{\nSensTaskHeld}{42}
\newcommand{\nSensScored}{115}\newcommand{\nSensHeld}{109}\newcommand{\nSensAch}{98}
\newcommand{\SensPenBase}{6.8}\newcommand{\SensSkateBase}{43.7}\newcommand{\SensJerkBase}{72}
\newcommand{\nSensParamsSmall}{22}\newcommand{\nSensParamsNone}{13}
\newcommand{\SensPenRiseMax}{0.2}

\newcommand{\nIntPairs}{56}\newcommand{\nIntBuilt}{59}\newcommand{\nIntSources}{10}\newcommand{\nIntChairs}{7}\newcommand{\nIntOmniFail}{6}
\newcommand{\IntOursHeld}{98}\newcommand{\IntOursAch}{92}\newcommand{\IntOursLoose}{95}
\newcommand{\IntGmrHeld}{4}\newcommand{\IntGmrAch}{4}\newcommand{\IntGmrLoose}{27}
\newcommand{\IntHoiHeld}{4}\newcommand{\IntHoiAch}{2}\newcommand{\IntHoiLoose}{62}
\newcommand{\IntOmniHeld}{22}\newcommand{\IntOmniAch}{22}\newcommand{\IntOmniLoose}{55}
\newcommand{\IntBaseHeldMax}{22}
\newcommand{\IntRowOurs}{\textbf{97\,/\,93} & \textbf{100\,/\,100} & \textbf{96\,/\,90} & \textbf{100\,/\,87} & \textbf{100\,/\,100}}
\newcommand{\IntRowGmr}{4\,/\,4 & 0\,/\,0 & 10\,/\,10 & 1\,/\,1 & 8\,/\,8}
\newcommand{\IntRowHoi}{4\,/\,3 & 0\,/\,0 & 0\,/\,0 & 5\,/\,2 & 0\,/\,0}
\newcommand{\IntRowOmni}{23\,/\,23 & 12\,/\,12 & 55\,/\,55 & 21\,/\,18 & 0\,/\,0}

\newcommand{\OursSubst}{91}\newcommand{\GmrSubst}{25}\newcommand{\HoiSubst}{32}\newcommand{\OmniSubst}{21}
\newcommand{\RelOurs}{88}\newcommand{\RelGmr}{38}\newcommand{\RelHoi}{75}\newcommand{\RelOmni}{62}
\newcommand{\SpurOurs}{0.28}\newcommand{\SpurGmr}{0.78}\newcommand{\SpurHoi}{0.75}\newcommand{\SpurOmni}{0.03}
\newcommand{\SpurNoneOurs}{80}\newcommand{\SpurNoneGmr}{72}\newcommand{\SpurNoneHoi}{72}\newcommand{\SpurNoneOmni}{98}
\newcommand{\TypeRowOurs}{\textbf{98\,/\,87} & \textbf{100\,/\,100} & \textbf{96\,/\,86} & \textbf{88\,/\,70} & \textbf{100\,/\,100} & \textbf{100\,/\,100}}
\newcommand{\TypeRowGmr}{11\,/\,4 & 17\,/\,17 & 11\,/\,11 & 0\,/\,0 & 9\,/\,9 & 44\,/\,44}
\newcommand{\TypeRowHoi}{2\,/\,0 & 26\,/\,26 & 27\,/\,25 & 17\,/\,16 & 18\,/\,9 & 61\,/\,61}
\newcommand{\TypeRowOmni}{4\,/\,4 & 17\,/\,17 & 16\,/\,16 & 3\,/\,2 & 0\,/\,0 & 56\,/\,56}

\newcommand{\CommonOursHeld}{98}\newcommand{\CommonOursAch}{94}\newcommand{\CommonOursLoose}{99}
\newcommand{\CommonGmrHeld}{16}\newcommand{\CommonGmrAch}{15}\newcommand{\CommonGmrLoose}{38}
\newcommand{\CommonHoiHeld}{26}\newcommand{\CommonHoiAch}{25}\newcommand{\CommonHoiLoose}{63}
\newcommand{\CommonOmniHeld}{21}\newcommand{\CommonOmniAch}{21}\newcommand{\CommonOmniLoose}{66}

\newcommand{\PlObjMax}{3.3}\newcommand{\PlObjMaxGmr}{11.1}\newcommand{\PlObjMaxHoi}{17.9}\newcommand{\PlObjMaxOmni}{0.4}
\newcommand{\PlObjPn}{1.4}\newcommand{\PlObjPnGmr}{8.6}\newcommand{\PlObjPnHoi}{15.6}\newcommand{\PlObjPnOmni}{0.0}
\newcommand{\PlObjFr}{0.2}\newcommand{\PlObjFrGmr}{11.5}\newcommand{\PlObjFrHoi}{17.1}\newcommand{\PlObjFrOmni}{0.0}
\newcommand{\PlFlMax}{2.4}\newcommand{\PlFlMaxGmr}{20.2}\newcommand{\PlFlMaxHoi}{52.1}\newcommand{\PlFlMaxOmni}{1.3}
\newcommand{\PlFlFr}{0.0}\newcommand{\PlFlFrGmr}{16.2}\newcommand{\PlFlFrHoi}{37.0}\newcommand{\PlFlFrOmni}{0.0}
\newcommand{\PlSkate}{39}\newcommand{\PlSkateGmr}{48}\newcommand{\PlSkateHoi}{73}\newcommand{\PlSkateOmni}{31}\newcommand{\PlSkatePerson}{35}
\newcommand{\PlSlide}{8.0}\newcommand{\PlSlideGmr}{12.6}\newcommand{\PlSlideHoi}{21.9}\newcommand{\PlSlideOmni}{0.2}
\newcommand{\PlUnsup}{0.0}\newcommand{\PlUnsupGmr}{7.8}\newcommand{\PlUnsupHoi}{0.1}\newcommand{\PlUnsupOmni}{13.4}
\newcommand{\PlSelf}{0.0}\newcommand{\PlSelfGmr}{9.1}\newcommand{\PlSelfHoi}{7.0}\newcommand{\PlSelfOmni}{9.7}
\newcommand{\PlSelfMax}{1.7}\newcommand{\PlSelfMaxGmr}{11.5}\newcommand{\PlSelfMaxHoi}{12.4}\newcommand{\PlSelfMaxOmni}{14.6}
\newcommand{\PlAcc}{6.4}\newcommand{\PlAccGmr}{22.3}\newcommand{\PlAccHoi}{8.5}\newcommand{\PlAccOmni}{20.1}
\newcommand{\PlJerk}{66}\newcommand{\PlJerkGmr}{721}\newcommand{\PlJerkHoi}{80}\newcommand{\PlJerkOmni}{794}
\newcommand{\PlPitch}{3.5}\newcommand{\PlPitchGmr}{7.8}\newcommand{\PlPitchHoi}{12.1}\newcommand{\PlPitchOmni}{11.1}
\newcommand{\PlRoll}{2.9}\newcommand{\PlRollGmr}{2.9}\newcommand{\PlRollHoi}{5.0}\newcommand{\PlRollOmni}{3.1}

\newcommand{\nPhysStepPairs}{12}\newcommand{\PhysNStep}{18}
\newcommand{\PhysOursStep}{55}\newcommand{\PhysGmrStep}{56}\newcommand{\PhysHoiStep}{30}\newcommand{\PhysOmniStep}{48}
\newcommand{\nPhysPairs}{144}
\newcommand{\PhysOursSucc}{92}
\newcommand{\PhysGmrSucc}{92}
\newcommand{\PhysHoiSucc}{77}
\newcommand{\PhysOmniSucc}{67}
\newcommand{\PhysOursTask}{69}
\newcommand{\PhysGmrTask}{60}
\newcommand{\PhysHoiTask}{56}
\newcommand{\PhysOmniTask}{51}
\newcommand{\PhysOursContact}{79}
\newcommand{\PhysGmrContact}{72}
\newcommand{\PhysHoiContact}{51}
\newcommand{\PhysOmniContact}{48}
\newcommand{\nPhysCommon}{106}
\newcommand{\PhysOursErr}{47.8}
\newcommand{\PhysGmrErr}{58.2}
\newcommand{\PhysHoiErr}{59.1}
\newcommand{\PhysOmniErr}{68.7}
\newcommand{\PhysOursGlobErr}{110.5}
\newcommand{\PhysGmrGlobErr}{102.3}
\newcommand{\PhysHoiGlobErr}{98.7}
\newcommand{\PhysOmniGlobErr}{105.1}
\newcommand{\PhysNSit}{45}\newcommand{\PhysNLean}{23}\newcommand{\PhysNRest}{109}\newcommand{\PhysNDrive}{181}\newcommand{\PhysNLie}{33}
\newcommand{\PhysOursSit}{97}\newcommand{\PhysOursLean}{81}\newcommand{\PhysOursRest}{69}\newcommand{\PhysOursDrive}{73}\newcommand{\PhysOursLie}{97}
\newcommand{\PhysGmrSit}{83}\newcommand{\PhysGmrLean}{77}\newcommand{\PhysGmrRest}{47}\newcommand{\PhysGmrDrive}{72}\newcommand{\PhysGmrLie}{94}
\newcommand{\PhysHoiSit}{71}\newcommand{\PhysHoiLean}{54}\newcommand{\PhysHoiRest}{43}\newcommand{\PhysHoiDrive}{79}\newcommand{\PhysHoiLie}{26}
\newcommand{\PhysOmniSit}{37}\newcommand{\PhysOmniLean}{59}\newcommand{\PhysOmniRest}{31}\newcommand{\PhysOmniDrive}{64}\newcommand{\PhysOmniLie}{48}

\definecolor{cvprblue}{rgb}{0.21,0.49,0.74}
\usepackage[pagebackref,breaklinks,colorlinks,allcolors=cvprblue]{hyperref}

\def\confName{CVPR}
\def\confYear{2027}

\title{BeyondContact: Function-Aware Retargeting of Human--Object Interactions to Humanoids and New Objects}

\author{Yusu Fang$^{1,2\ddagger}$ \quad Zhenyu Wei$^{2,3*}$ \quad Jingze Zhang$^{1,2*}$\\
Jingya Wang$^{3}$ \quad Baoxiong Jia$^{2\dagger}$ \quad Siyuan Huang$^{2\dagger}$\\[2pt]
$^{1}$Peking University \quad $^{2}$State Key Laboratory of General Artificial Intelligence, BIGAI\\
$^{3}$ShanghaiTech University\\[2pt]
{\normalsize $^{*}$Equal contribution \quad $^{\dagger}$Equal advising \quad $^{\ddagger}$Work done during an internship at BIGAI}\\[2pt]
{\normalsize\url{https://daydreamer-f.github.io/BeyondContact/}}
}

\begin{document}
\parfillskip=0pt plus 0.7\columnwidth
\twocolumn[{%
\renewcommand\twocolumn[1][]{#1}%
\maketitle
\begin{center}
  \centering
  \includegraphics[width=0.95\textwidth]{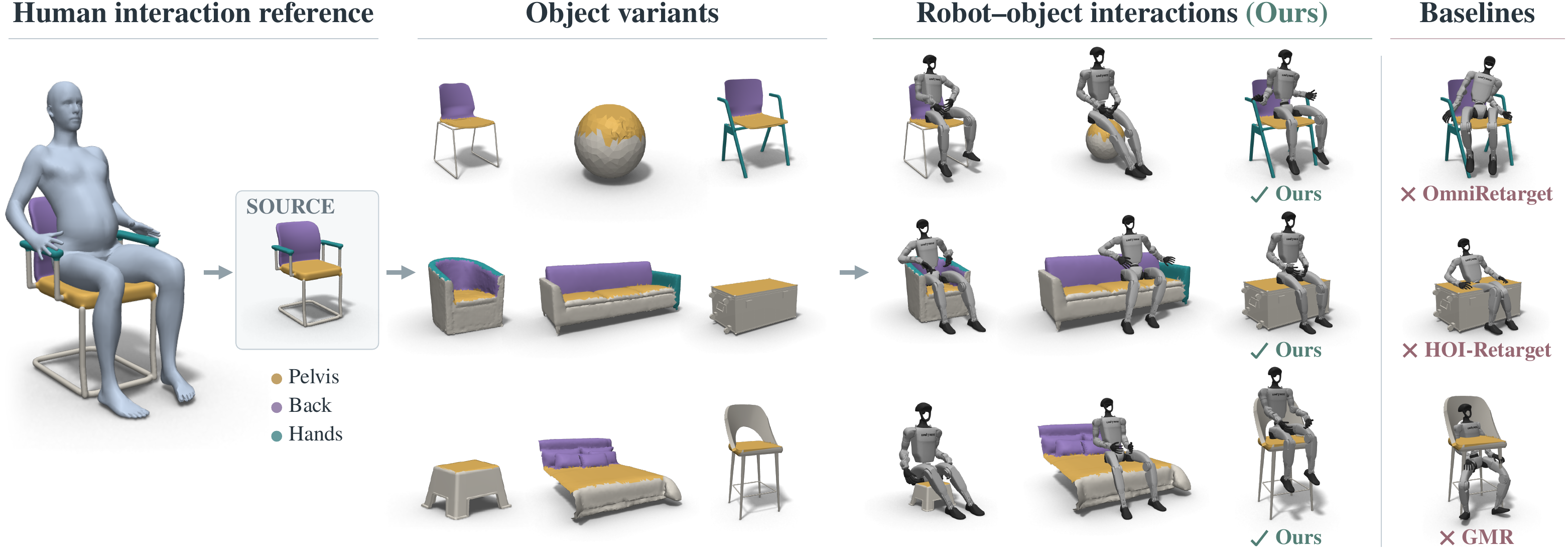}
  \captionof{figure}{A human sitting interaction retargeted to nine objects by our method, next to three failures of geometry-preserving retargeters.}
  \label{fig:teaser}
\end{center}
}]

\begin{abstract}

Teaching humanoid robots to interact with objects is bottlenecked by data, and motion capture of human--object interaction is the most scalable source of it.
Yet each demonstration records one person with one object, whereas a robot has different proportions and meets objects that differ in shape, size and parts.
Existing retargeting methods transfer the demonstration's geometry---the person's poses or the locations of contacts---and on a new body or object this geometry no longer accomplishes the interaction.
We propose function-aware retargeting, which transfers what each contact is for rather than where it is.
It represents an interaction as a \emph{contact program}, in which a large language model and physical analysis give every contact a function and an importance.
The function decides where a contact goes on the new object, and the importance decides which contacts give way; a contact-first whole-body optimization then realizes the contacts, verifies their function, and completes the missing motion.
Across \nDatasets{} datasets and diverse object variations, our method holds \OursHeld\% of the contacts and achieves their function for \OursAch\%, whereas recent retargeters hold at most \BaseHeldMax\%.
Human judgments confirm the gap, policies that track our motions in physics simulation complete the task most often, and a real humanoid executes the retargeted motions.
Generalizing a single demonstration to new bodies and objects turns existing human data into scalable training data for humanoid interaction.
\end{abstract}

\section{Introduction}
\label{sec:intro}

Humanoid robots require extensive contact-rich, whole-body skills to operate in human-centric environments, which demand massive amounts of interaction data for learning. While teleoperation~\cite{he2024omnih2o,fu2024humanplus,ze2025twist} is the standard data collection method, it is prohibitively unscalable, requiring a coupled robot, operator and matched physical setup for every demonstration. Human motion capture, conversely, provides a vast and expanding repository of human--object interactions~\cite{bhatnagar2022behave,li2023omomo,zhang2023neuraldome,zhao2024imhd,kim2025parahome,jiang2024trumans,lu2025humoto}. Learning from this motion data typically requires carefully designed retargeting algorithms~\cite{yang2025omniretarget, araujo2025gmr, shin2026hoiretarget} to bridge the morphological gap between humans and robots. Nonetheless, existing retargeters are often limited to the recorded human--object pair, lacking the ability to generalize along the two axes that deployment requires: (i) across bodies, to account for kinematic differences, and (ii) across objects, to adapt to novel instances that share the same interaction semantics but differ in geometry and scale. Crucially, a retargeter capable of this dual generalization is the key to addressing humanoid--object interaction at scale.\looseness=-1

Yet this goal exposes a fundamental limitation of current approaches: they are strictly \emph{geometry-preserving}. They typically copy joint poses and keypoints~\cite{araujo2025gmr}, or transfer spatial relations~\cite{yang2025omniretarget} or exact contact locations~\cite{shin2026hoiretarget,cao2026umr} to force the robot to maintain the contacts in the original human--object interaction. These methods bring the body close to the object, but none optimizes for whether a contact still serves its original purpose, so they fail when the morphology or the object changes (\cref{fig:teaser}). For instance, a short robot cannot preserve contact with both a chair seat and the ground without assuming implausible poses; similarly, a novel object like a flight case lacks a backrest or armrests, yet can still function as a seat. Consequently, existing methods lose most of the contacts that the interaction relies on, even when the object is left unchanged.

To scale across bodies and objects, we argue that what must transfer is not the geometry of a contact, but its defining function, such as bearing the body's weight in sitting. Just as a child in an adult's chair remains seated even if their feet dangle, or a person on a backless stool sits upright and drops the optional backrest contact, the core task succeeds as long as the defining functional contacts are preserved.

Motivated by the aforementioned insights, we propose \emph{function-aware retargeting}, which transfers what each contact is for rather than where it is. As shown in \cref{fig:pipeline}, we first construct \emph{contact programs} from existing human--object interaction datasets, recording the timing of every contact and using a large language model and physical analysis to infer its semantic purpose and relative importance. To execute this program on novel objects, \emph{functional binding} maps original human contacts to semantically equivalent object parts. This step adjusts for the robot's morphology and safely releases less important contacts if corresponding object parts are missing.
Finally, a \emph{contact-first whole-body optimization} realizes the function-aware interaction, where the assigned importance decides which contacts give way when a perfect fit is kinematically impossible. Within this loop, every contact is verified against its original functional intent after each solve and refined upon failure. Motion that the demonstration lacks, such as a jump onto a higher seat, is synthesized by a motion generator and validated by a vision--language model.
In this framework, language models supply the semantic understanding while physics and optimization ensure grounded execution. By deriving decisions from function rather than geometry, our retargeter generalizes automatically and scales without requiring per-object annotations.

To evaluate our approach, we construct a rigorous benchmark from \nDatasets{} human--object interaction datasets, including BEHAVE~\cite{bhatnagar2022behave}, OMOMO~\cite{li2023omomo}, etc., where target objects are scaled, modified with added or missing parts, or replaced entirely. While prior evaluations rely on spatial heuristics such as contact duration~\cite{yang2025omniretarget} or proximity to human contact points~\cite{shin2026hoiretarget}, we introduce novel and human-corroborated functional metrics to verify whether every contact lands on a semantically appropriate region and successfully achieves its purpose. Under these metrics, our method holds \OursHeld\% of target contacts and fulfills their function for \OursAch\%, whereas recent baselines~\cite{araujo2025gmr,yang2025omniretarget,shin2026hoiretarget} hold at most \BaseHeldMax\%. In physics simulations, tracking policies trained on our motions achieve the highest success rates and lowest pose errors among all methods. Finally, validated on real physical humanoids, these retargeted motions form a new dataset of function-preserving interactions, which lets interaction learning scale directly with human data. In summary, our contributions are:

\begin{itemize}
 \item \emph{Function-aware retargeting} of human--object interactions, which transfers the function of each contact rather than its geometry and generalizes a single demonstration to new bodies and objects.
 \item A pipeline of contact programs, functional binding and contact-first in-the-loop optimization that produces physically valid motion, in which language models supply the function of each contact and of each object part, and a check of the synthesized motion.
 \item A benchmark for new objects and an evaluation protocol with metrics of function preservation, together with a dataset of function-preserving humanoid \mbox{interaction motions.}
\end{itemize}

\section{Related Work}
\label{sec:related}

\paragraph{Learning humanoid skills from human motion.}
Human motion is the main source of whole-body skills for humanoid robots: it is retargeted to the robot and imitated by tracking policies trained with reinforcement learning~\cite{peng2018deepmimic,luo2023phc,he2024h2o,cheng2024exbody,he2025asap,liao2026beyondmimic}.
Recent work extends tracking to interactions with objects and scenes, for simulated characters~\cite{xu2025intermimic} and for robots that learn from motion capture or videos~\cite{allshire2025videomimic,weng2025hdmi,zhao2025resmimic,li2026contactmimic,chen2026scenebot,cao2026weave}, and many of these methods reward contacts or condition the policy on contact labels.
The robot policies imitate retargeted references, and their contact labels and rewards are read from these references or from the human motion~\cite{li2026contactmimic,chen2026scenebot}.
Our method provides references in which every contact serves its function on the robot's body and on the given object, for any of these learners.

\paragraph{Motion retargeting.}
Retargeting adapts a motion to a character of different proportions while satisfying kinematic constraints~\cite{gleicher1998retargetting,ioannidis2026primoretarget}.
To keep interactions intact, graphics methods preserve the spatial relations between body parts and objects~\cite{ho2010interaction}, contacts without interpenetration~\cite{villegas2021contact}, or self-contacts and proximities on characters of very different shapes~\cite{cheynel2025reconform,choi2026space}.
For humanoid robots, GMR~\cite{araujo2025gmr} matches the person's joint orientations and keypoints, and OmniRetarget~\cite{yang2025omniretarget} preserves an interaction mesh between the body, the object and the terrain under hard kinematic constraints. HOI-Retarget~\cite{shin2026hoiretarget} and VICAR~\cite{kalaria2026vicar} track contact targets given in the object or the world frame, UMR~\cite{cao2026umr} transfers contacts through learned dense correspondences between human and robot surfaces, and OTRetarget~\cite{besset2026otretarget} transports signed distances and closest surface points between human, robot and object with optimal transport.
Two concurrent methods use a vision--language model: STR~\cite{shi2026str} lets it select the body parts and keyframes that receive more weight and solver iterations, and REACT~\cite{shibata2026react} lets it identify the semantically meaningful contacts between two people.
All of these methods preserve the geometry of the demonstrated interaction, whether joint poses, body--object relations or contact locations, and weight it by priorities that are fixed or chosen per body part.
We instead retarget the function of each contact, which decides where the contact goes on a different object, how much the task depends on it, and whether the retargeted motion still serves it.

\paragraph{Understanding interaction and function.}
Functional correspondence relates objects of different shapes through the parts that serve the same function~\cite{lai2021functional}, dense object descriptors transfer manipulation skills across object instances~\cite{simeonov2022ndf}, and part segmentation of 3D shapes~\cite{liu2025partfield} makes such parts explicit.
Language and vision--language models supply knowledge of function without task-specific training: they ground instructions in robot affordances~\cite{ichter2022saycan}, close the loop with feedback during execution~\cite{huang2022innermonologue}, and compose value maps or keypoint constraints for motion optimization~\cite{huang2023voxposer,huang2024rekep}. UniHSI~\cite{xiao2024unihsi} lets a language model plan human--scene interactions as chains of contacts.
Generative models synthesize human interactions with scenes and objects from goals or text~\cite{hassan2021samp,zhang2022couch,li2024chois}.
We bring these ingredients to retargeting: language and vision--language models read the function and importance of each contact and the functions of object parts and check the retargeted motion, and a motion generator~\cite{rempe2026kimodo} only adds the transitions that a new body or object requires, while every contact still comes from the demonstration.

\section{Method}
\label{sec:method}

\label{sec:setup}

\begin{figure*}[t]
  \centering
  \includegraphics[width=\linewidth]{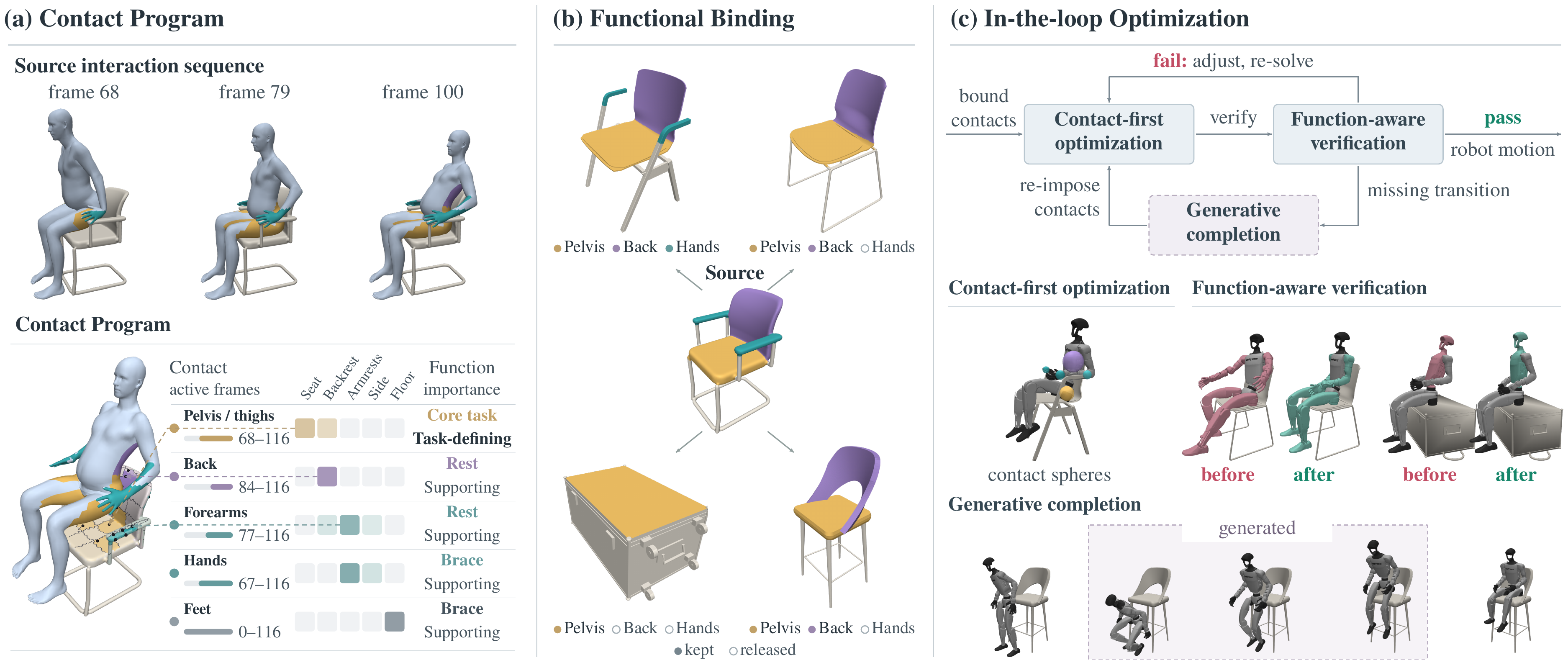}
  \caption{Overview.
  (a) The contact program records which body part touches which surface and when, with the function and importance of every contact.
  (b) Functional binding maps each contact to the part of the new object that serves the same function and releases a contact whose part is missing.
  (c) In-the-loop optimization: a contact-first whole-body optimization realizes the contacts, function-aware verification checks each one by the criterion of its function, adjusts the contacts that fail and solves again, and generative completion adds motion that the demonstration lacks.}
  \label{fig:pipeline}
\end{figure*}

A demonstration consists of a human mesh sequence $\{\mathbf V_t\}_{t=1}^{T}$ fitted with SMPL or SMPL-X~\cite{loper2015smpl,pavlakos2019smplx} and a source object $\mathcal O^s$ with poses $\{\mathbf T^s_t\}$. Given a target object $\mathcal O^g$ with poses $\{\mathbf T^g_t\}$, we synthesize a humanoid motion $\mathbf q_{1:T}$ that reproduces the interaction, where $\mathbf q_t$ stacks the floating-base pose and the joint angles.
As the robot differs from the human in morphology and the target object $\mathcal{O}^g$ may differ from source object $\mathcal{O}^s$ in shape, scale, or part structure, a demonstrated contact may need to shift location, be established in a different posture, or be omitted when no counterpart exists.
We therefore decouple what the interaction requires from how it is realized, as illustrated in \cref{fig:pipeline}.
Specifically, a \emph{contact program} expresses the requirements (\cref{sec:program}), \emph{functional binding} finds where the target object can meet them (\cref{sec:binding}), and an \emph{in-the-loop optimization} realizes them on the robot, verifies the result against the function of every contact and adjusts the realization (\cref{sec:solve}).

\subsection{Contact Program}
\label{sec:program}
A contact program $\mathcal P$ records which contacts the interaction consists of, what each contact is for and how much the interaction depends on it:
\begin{equation}
 \mathcal P=\bigl(a,\{c_i\}_{i=1}^{N}\bigr),\qquad
 c_i=(b_i,\mathcal S_i,\mathcal T_i,u_i,\ell_i),
 \label{eq:program}
\end{equation}
where $a$ describes the activity in one sentence and clause $c_i$ states that body chain $b_i$ touches the surfaces $\mathcal S_i$, a set of object parts or the ground, during the frames $\mathcal T_i$, with function $u_i$ (\eg resting, bracing or manipulating) and importance $\ell_i$ (task-defining, supporting or incidental).
Where a contact lies belongs to the demonstrated body and object, whereas its intent and importance belong to the interaction: the pelvis on a seat defines sitting on any seat, while a forearm on an armrest supports the way this person sits.
The program passes $b_i$, $\mathcal T_i$, $u_i$ and $\ell_i$ on unchanged and leaves the location to be found again on the target.

\paragraph{Contacts and mechanical support.}
A body vertex is in contact when its signed distance to the object or the ground falls below a threshold. Each of 13 body chains, such as the pelvis and thighs or a forearm, that stays in contact gives one clause, with its surfaces $\mathcal S_i$ and frames $\mathcal T_i$.
A quasi-static analysis then measures how much the body relies on each clause, by finding contact forces that carry the body weight and balance its moments.
At every frame, each active contact contributes points $\mathbf p_k$ with the edges $\mathbf e_k$ of their linearized friction cones, and a quadratic program distributes the body weight over the edges:
\begin{equation}
\begin{aligned}
\min_{\boldsymbol{\lambda}\geq\mathbf{0},\,\mathbf{s}}\ & \textstyle\sum_k \lambda_k^2/a_k + w_s\|\mathbf{s}\|^2 \\
\text{s.t.}\ & \textstyle\sum_k \lambda_k\mathbf{e}_k + \mathbf{s}_f = \hat{\mathbf{z}} + \ddot{\mathbf{c}}/g, \\
& \textstyle\sum_k (\mathbf{p}_k-\mathbf{c})\times\lambda_k\mathbf{e}_k + \mathbf{s}_\tau = \mathbf{0},
\end{aligned}
\label{eq:statics}
\end{equation}
where $\mathbf c$ is the center of mass, $\hat{\mathbf z}$ points upward, $a_k$ is the contact area of point $k$, $g$ is the gravitational acceleration, and $\mathbf s=(\mathbf s_f,\mathbf s_\tau)$ is a slack penalized by the large weight $w_s$.
The load share of a clause is the sum of its $\lambda_k$, in units of body weight.
To test whether balance needs a contact, we remove it and solve \cref{eq:statics} again: the contact is necessary if the remaining contacts can no longer balance the body or need markedly more effort to do so.

\paragraph{Function and importance.}
Mechanics reveals the contacts that carry the body but not what the person intends: a hand on an armrest carries little load yet is part of how the person sits, while a shin brushing a chair leg serves no purpose.
A large language model therefore reads the interaction from rendered keyframes, the contact timeline and the mechanical estimates, summarizes the activity $a$, and assigns $u_i$ and $\ell_i$ to every clause by majority vote.
The model only interprets the interaction; it never outputs constraints, weights or frames.
Physics corrects the labels in three cases: a load-bearing contact that balance needs in most of its frames is task-defining whatever its label, a contact that bears load is never labeled below supporting, and a contact labeled incidental that bears no load is dropped.\looseness=-1

\subsection{Functional Binding}
\label{sec:binding}
Binding finds, for every clause, the region of the target object that serves the same function for the same body part.

\paragraph{Part functions.}
We segment both objects into parts by clustering PartField features~\cite{liu2025partfield} and ask a vision--language model which body regions would touch each part when activity $a$ is performed with this object.
The question is asked separately for the source and the target, so a target part is labeled by how a person would use \emph{this} object: a chair seat and the top of a flight case both afford sitting.
Each object is further divided into functional surfaces, such as a seat or the front of a backrest, on which contacts are placed.
A surface offers the functions of the parts that cover it, that is, the body regions it can receive, and is divided into a $G\times G$ grid of cells, so that a location on one surface can be carried to another.\looseness=-1

\paragraph{Binding rule.}
Candidate regions come from a dense map between surface samples of the two objects, computed by semi-relaxed fused Gromov--Wasserstein transport~\cite{vayer2019fgw,vincentcuaz2022srgw} over PartField features, height above the main support surface, normals and within-object distances.
Each clause is split into rows, one for every body region and source surface that carries a substantial share of its contact; sitting on a chair, for instance, gives one row for the pelvis on the seat and one for each thigh.
A row $r$ on source surface $s$ is bound to the target surface to which the map sends it, provided that this surface offers the body region the functions that $s$ offered; otherwise to a surface of the same orientation that offers them; otherwise the row has no counterpart.
For every clause, binding returns
\begin{equation}
 \mathcal B_i=\bigl\{(s_r,\mathbf p_{r,t},\mathcal D_{r,t})\bigr\}_{r\in c_i},
 \label{eq:binding}
\end{equation}
the target surface $s_r$ of each bound row, a target point $\mathbf p_{r,t}$ at the person's normalized contact location on $s_r$, and a box $\mathcal D_{r,t}$ of cells around it that the robot's body part has to touch, both carried by the object pose $\mathbf T^g_t$.
The targets adapt to the robot's body. On a seat, the person's distance from the front edge is scaled by the ratio of robot to human thigh length, so that the robot's knees reach the edge and its shins can hang, and a hand that pushes or pulls the object stays on the side from which the person acts.
A supporting clause is released when most of its rows have no counterpart, and the freed body part comes to rest; a task-defining clause keeps the rows that can be realized.
Binding thus releases a contact or moves it to another surface only when the target lacks the corresponding part, and whenever the part exists, the contact is kept as demonstrated.\looseness=-1

\subsection{In-the-loop Optimization}
\label{sec:solve}
A contact-first whole-body optimization realizes the bound contacts on the robot.
A contact can be held without serving its function, for instance by an arm contorted to reach a distant armrest, so the loop verifies every contact against its function, adjusts the realization and solves again.

\paragraph{Contact-first objective.}
We represent the robot's surface by spheres $(\mathbf x_k(\mathbf q),\rho_k)$, those of its collision model complemented by spheres on its visual mesh.
A row $r$ served by sphere $k$ has the gap $g_{r,t}=\phi_{s_r}(\mathbf x_k(\mathbf q_t))-\rho_k$ to its target surface, where $\phi_{s_r}$ is the signed distance to $s_r$, and the contact energy
\begin{equation}
\begin{aligned}
 E_{r,t}={}&[g_{\min}-g_{r,t}]_+^2+[g_{r,t}-g_{\max}]_+^2\\
 &+\beta\,d_{\mathcal D}(\mathbf x_k)^2+\gamma\,\|\Pi(\mathbf x_k-\mathbf p_{r,t})\|^2,
\end{aligned}
\label{eq:contact}
\end{equation}
which keeps the gap within a narrow band $[g_{\min},g_{\max}]$ around touching, penalizes the distance $d_{\mathcal D}$ by which the sphere leaves the box $\mathcal D_{r,t}$, and draws the sphere toward the target point within the surface: $\Pi$ removes the component along the surface normal, which the gap already controls; $\beta$ and $\gamma$ are fixed weights, and $[\cdot]_+=\max(\cdot,0)$.
With $\mathcal A_t$ the rows active at frame $t$, the robot motion solves
\begin{equation}
\begin{aligned}
 \min_{\mathbf q_{1:T}}\ &\sum_{t=1}^{T}\Bigl(w_0E^{\mathrm{phys}}_t+\!\!\sum_{r\in\mathcal A_t}\!\!w_rE_{r,t}+w_2E^{\mathrm{bal}}_t\\[-3pt]
 &\qquad\ +E^{\mathrm{ref}}_t+\lambda_{\mathrm{im}}E^{\mathrm{im}}_t\Bigr)+E^{\mathrm{sm}}\\
 \text{s.t.}\ \ &\mathbf q_{\min}\leq\mathbf q_t\leq\mathbf q_{\max},\quad t=1,\dots,T,
\end{aligned}
\label{eq:objective}
\end{equation}
with $w_0\gg w_1\gg w_2$.
$E^{\mathrm{phys}}$ penalizes penetration of the object, the ground and the robot itself, and violations of the velocity and acceleration limits.
Every contact that the target can realize enters the sum, with $w_r=w_1$ for a task-defining contact on its main surface and $w_r=w_2$ for the remaining rows, so that importance decides which contact gives way when two conflict.
$E^{\mathrm{bal}}$ confines the center of mass to the region that the support contacts can balance whenever the person is quasi-statically balanced.
$E^{\mathrm{ref}}$ tracks a nominal motion $\bar{\mathbf q}_{1:T}$, obtained by matching the person's keypoints and the directions of the trunk, the limb segments and the hands, without the object, so that the robot does not distort its body to reach a contact; $E^{\mathrm{im}}$, with weight $\lambda_{\mathrm{im}}$, is an interaction mesh~\cite{ho2010interaction,yang2025omniretarget} that preserves the spatial relation of body and object; and $E^{\mathrm{sm}}$ smooths the motion and keeps planted feet from sliding.
We minimize \cref{eq:objective} by sequential quadratic programming, first frame by frame from several initializations and then jointly over the whole sequence.\looseness=-1

\paragraph{Contact-first selection and sphere selection.}
Two choices inside the solver follow the contacts rather than the objective.
The robot touches with the part of its own surface that best reaches the target region, which is selected again as the solve proceeds.
Among the candidate solutions from the different initializations, we keep the one that holds the most task-defining contacts, then the most contacts overall, and only then the lowest objective, so a cheaper solution that has lost a task-defining contact never replaces one that keeps it.\looseness=-1

\paragraph{Function-aware verification.}
After a solve, every contact is checked with the criterion of its function: a seat contact must bear the body, a back contact must lean as the person does, a hand that pushes or pulls must move the object from the person's side, and a resting arm must not be kept in place by a raised elbow.
Verification also compares the whole body with the person, so that the robot's posture stays close to the person's.
We attribute a failed check to its cause (reach, collision, a conflict with another contact, or posture), adjust the realization accordingly, mildest first, and solve again; under a seat that is too high, for example, the feet are released, so that the robot sits with its legs hanging.
Contacts on parts that exist and can be held are never released, and a re-solve is kept only if no task-defining contact degrades.
Throughout the loop the program stays fixed, and verification changes how a contact is realized, never what it is for.\looseness=-1

\paragraph{Generative completion.}
\label{sec:completion}
Retargeting keeps the timing of the demonstration, but a new body or object can require motion that the person never made, such as getting onto a seat that is too high to sit down on.
The completion stage synthesizes such motion with Kimodo~\cite{rempe2026kimodo}, a text- and constraint-conditioned motion generator for the robot, and returns every result to our optimization, which re-imposes the contact program.
It also regenerates the motion of the limbs whose contacts were released, and a vision--language model checks that each result achieves the function in a natural way.\looseness=-1

\section{Experiments}
\label{sec:exp}

\newcommand{\topmetric}[1]{\multicolumn{7}{c}{#1}}
\newcommand{\botmetric}[1]{\multicolumn{4}{c}{#1}}

\begin{table*}[t]
  \centering
  \footnotesize
  \setlength{\tabcolsep}{2pt}
  \begin{tabular}{@{}l*{56}{c}@{}}
    \toprule
    & \topmetric{Held}
    & \topmetric{Achieved}
    & \topmetric{Ach.\ w/ subst.}
    & \topmetric{3\,cm}
    & \topmetric{Human labels}
    & \topmetric{Release acc.$^\dagger$}
    & \topmetric{Spurious$^\dagger$}
    & \topmetric{No spurious$^\dagger$} \\
    & \topmetric{(\%)\,$\uparrow$}
    & \topmetric{(\%)\,$\uparrow$}
    & \topmetric{(\%)\,$\uparrow$}
    & \topmetric{(\%)\,$\uparrow$}
    & \topmetric{(\%)\,$\uparrow$}
    & \topmetric{(\%)\,$\uparrow$}
    & \topmetric{(per pair)\,$\downarrow$}
    & \topmetric{(\% pairs)\,$\uparrow$} \\
    \midrule
    GMR~\cite{araujo2025gmr}
    & \topmetric{\GmrHeld}
    & \topmetric{\GmrAch}
    & \topmetric{\GmrSubst}
    & \topmetric{\GmrLoose}
    & \topmetric{\HumGmrHeld\,/\,\HumGmrAch}
    & \topmetric{\RelGmr}
    & \topmetric{\SpurGmr}
    & \topmetric{\SpurNoneGmr} \\
    HOI-Retarget~\cite{shin2026hoiretarget}
    & \topmetric{\underline{\HoiHeld}}
    & \topmetric{\underline{\HoiAch}}
    & \topmetric{\underline{\HoiSubst}}
    & \topmetric{\underline{\HoiLoose}}
    & \topmetric{\underline{\HumHoiHeld\,/\,\HumHoiAch}}
    & \topmetric{\underline{\RelHoi}}
    & \topmetric{\SpurHoi}
    & \topmetric{\SpurNoneHoi} \\
    OmniRetarget~\cite{yang2025omniretarget}
    & \topmetric{\OmniHeld}
    & \topmetric{\OmniAch}
    & \topmetric{\OmniSubst}
    & \topmetric{\OmniLoose}
    & \topmetric{\HumOmniHeld\,/\,\HumOmniAch}
    & \topmetric{\RelOmni}
    & \topmetric{\textbf{\SpurOmni}}
    & \topmetric{\textbf{\SpurNoneOmni}} \\
    Ours
    & \topmetric{\textbf{\OursHeld}}
    & \topmetric{\textbf{\OursAch}}
    & \topmetric{\textbf{\OursSubst}}
    & \topmetric{\textbf{\OursLoose}}
    & \topmetric{\textbf{\HumOursHeld\,/\,\HumOursAch}}
    & \topmetric{\textbf{\RelOurs}}
    & \topmetric{\underline{\SpurOurs}}
    & \topmetric{\underline{\SpurNoneOurs}} \\

    \midrule

    & \multicolumn{12}{c}{Object penetration}
    & \multicolumn{8}{c}{Floor penetration}
    & \multicolumn{12}{c}{Feet and support}
    & \multicolumn{8}{c}{Self-collision}
    & \multicolumn{8}{c}{Smoothness (p95)}
    & \multicolumn{8}{c}{Trunk deviation} \\
    \cmidrule(lr){2-13}
    \cmidrule(lr){14-21}
    \cmidrule(lr){22-33}
    \cmidrule(lr){34-41}
    \cmidrule(lr){42-49}
    \cmidrule(l){50-57}
    & \botmetric{max}
    & \botmetric{p95}
    & \botmetric{$>$1\,cm}
    & \botmetric{max}
    & \botmetric{$>$1\,cm}
    & \botmetric{speed}
    & \botmetric{sliding}
    & \botmetric{unsupp.}
    & \botmetric{$>$1\,cm}
    & \botmetric{max}
    & \botmetric{acc.}
    & \botmetric{jerk}
    & \botmetric{pitch}
    & \botmetric{roll} \\
    & \botmetric{(mm)}
    & \botmetric{(mm)}
    & \botmetric{(\%)}
    & \botmetric{(mm)}
    & \botmetric{(\%)}
    & \botmetric{(mm/s)}
    & \botmetric{(\%)}
    & \botmetric{(\%)}
    & \botmetric{(\%)}
    & \botmetric{(mm)}
    & \botmetric{(rad/s$^2$)}
    & \botmetric{(rad/s$^3$)}
    & \botmetric{($^\circ$)}
    & \botmetric{($^\circ$)} \\
    \midrule
    GMR~\cite{araujo2025gmr}
    & \botmetric{\PlObjMaxGmr}
    & \botmetric{\PlObjPnGmr}
    & \botmetric{\PlObjFrGmr}
    & \botmetric{\PlFlMaxGmr}
    & \botmetric{\PlFlFrGmr}
    & \botmetric{\PlSkateGmr}
    & \botmetric{\PlSlideGmr}
    & \botmetric{\PlUnsupGmr}
    & \botmetric{\PlSelfGmr}
    & \botmetric{\underline{\PlSelfMaxGmr}}
    & \botmetric{\PlAccGmr}
    & \botmetric{\PlJerkGmr}
    & \botmetric{\underline{\PlPitchGmr}}
    & \botmetric{\textbf{\PlRollGmr}} \\
    HOI-Retarget~\cite{shin2026hoiretarget}
    & \botmetric{\PlObjMaxHoi}
    & \botmetric{\PlObjPnHoi}
    & \botmetric{\PlObjFrHoi}
    & \botmetric{\PlFlMaxHoi}
    & \botmetric{\PlFlFrHoi}
    & \botmetric{\PlSkateHoi}
    & \botmetric{\PlSlideHoi}
    & \botmetric{\underline{\PlUnsupHoi}}
    & \botmetric{\underline{\PlSelfHoi}}
    & \botmetric{\PlSelfMaxHoi}
    & \botmetric{\underline{\PlAccHoi}}
    & \botmetric{\underline{\PlJerkHoi}}
    & \botmetric{\PlPitchHoi}
    & \botmetric{\PlRollHoi} \\
    OmniRetarget~\cite{yang2025omniretarget}
    & \botmetric{\textbf{\PlObjMaxOmni}}
    & \botmetric{\textbf{\PlObjPnOmni}}
    & \botmetric{\textbf{\PlObjFrOmni}}
    & \botmetric{\textbf{\PlFlMaxOmni}}
    & \botmetric{\textbf{\PlFlFrOmni}}
    & \botmetric{\textbf{\PlSkateOmni}}
    & \botmetric{\textbf{\PlSlideOmni}}
    & \botmetric{\PlUnsupOmni}
    & \botmetric{\PlSelfOmni}
    & \botmetric{\PlSelfMaxOmni}
    & \botmetric{\PlAccOmni}
    & \botmetric{\PlJerkOmni}
    & \botmetric{\PlPitchOmni}
    & \botmetric{\PlRollOmni} \\
    Ours
    & \botmetric{\underline{\PlObjMax}}
    & \botmetric{\underline{\PlObjPn}}
    & \botmetric{\underline{\PlObjFr}}
    & \botmetric{\underline{\PlFlMax}}
    & \botmetric{\textbf{\PlFlFr}}
    & \botmetric{\underline{\PlSkate}}
    & \botmetric{\underline{\PlSlide}}
    & \botmetric{\textbf{\PlUnsup}}
    & \botmetric{\textbf{\PlSelf}}
    & \botmetric{\textbf{\PlSelfMax}}
    & \botmetric{\textbf{\PlAcc}}
    & \botmetric{\textbf{\PlJerk}}
    & \botmetric{\textbf{\PlPitch}}
    & \botmetric{\textbf{\PlRoll}} \\
    \bottomrule
  \end{tabular}

  \caption{Comparison on the \nTestPairs{} test pairs; best in bold, second best underlined.
  Human labels: held\,/\,achieved on the contacts that the annotators label as necessary (\nScoredPairs{} pairs).
  Bottom section and $^\dagger$: on the \nOmniOut{} pairs for which every method returns a motion.}
  \label{tab:main}
\end{table*}

\begin{figure*}[t]
  \centering
  \includegraphics[width=\linewidth]{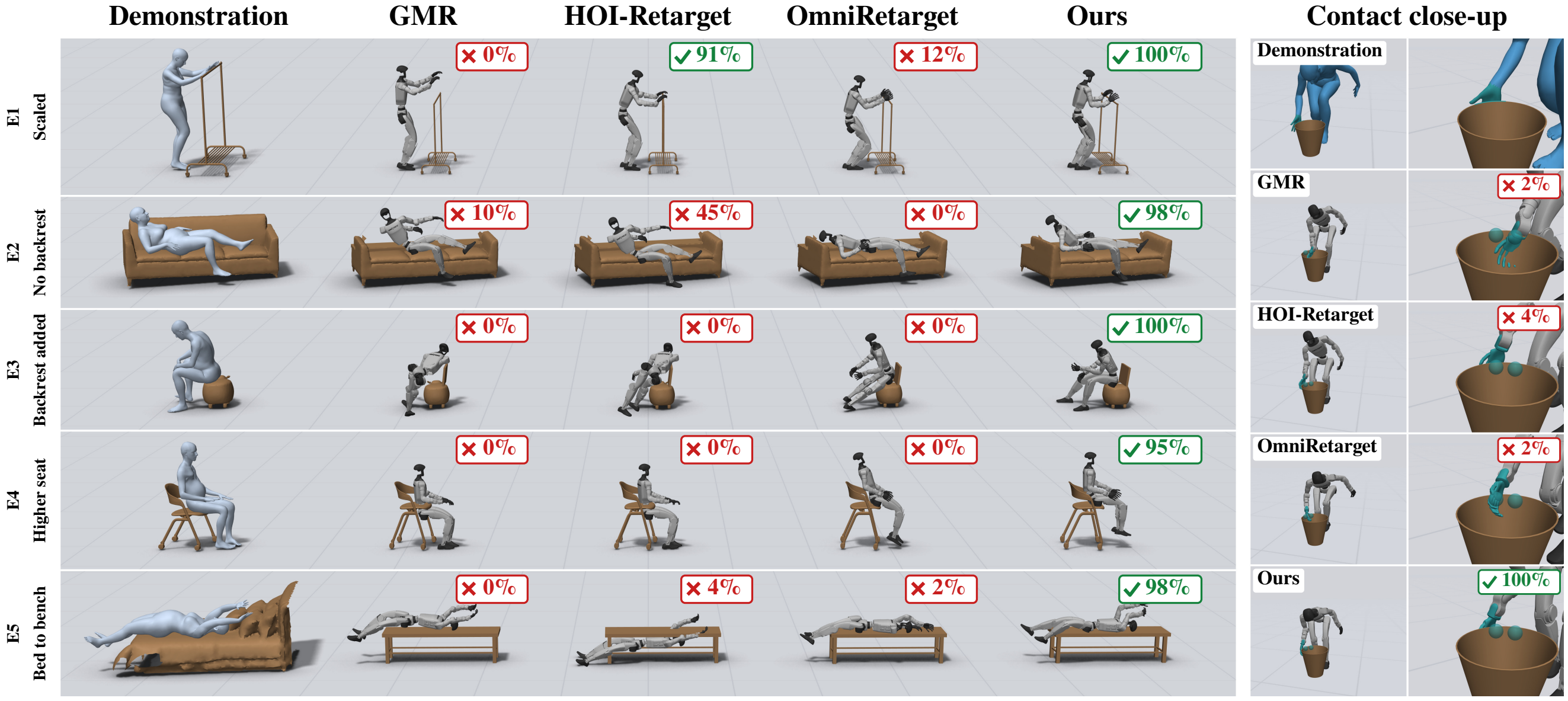}
  \caption{Qualitative comparison on edited objects, one pair per kind of edit, with a close-up of the hand contact and its target cells on a scaled trash can.
  A check marks a key contact that is held and achieves its function, and the percentage is the share of the contact's frames in the shown sequence in which it touches its target.}
  \label{fig:qual}
\end{figure*}
\begin{figure*}[t]
  \centering
  \includegraphics[width=\linewidth]{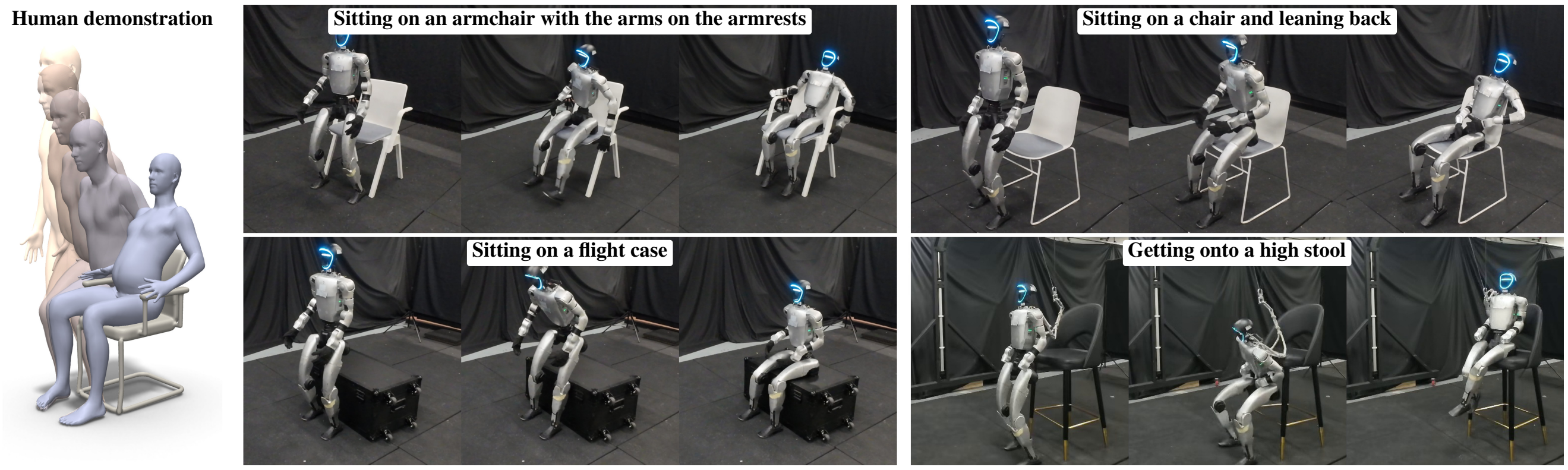}
  \caption{Real-robot execution of four retargeted motions generated by our method.}
  \label{fig:real}
\end{figure*}

\subsection{Setup}
\label{sec:benchmark}
\paragraph{Data.}
We build a benchmark from \nDatasets{} human--object interaction datasets: BEHAVE~\cite{bhatnagar2022behave}, OMOMO~\cite{li2023omomo}, HODome~\cite{zhang2023neuraldome}, IMHD~\cite{zhao2024imhd}, TRUMANS~\cite{jiang2024trumans}, ParaHome~\cite{kim2025parahome} and HUMOTO~\cite{lu2025humoto}.
The demonstrations cover sitting, leaning, lying, stepping, resting, bracing, pushing, pulling, lifting, carrying, opening and closing.
Each demonstration is paired with a target object: the demonstrated object itself (E0), or an edited version that is scaled (E1), loses parts (E2), gains parts (E3), has its support surface lowered or raised (E4), or is replaced by another object that serves the same purpose (E5).
We clean the source motions and exclude sequences and edits with generic rules on data quality (\suppref{sec:supp_data}).
All parameters were set on training pairs, and we report results on \nTestPairs{} test pairs from other source sequences.
The robot is a Unitree G1 with 29 degrees of freedom; the method is not tied to it and also runs on other humanoids (\cref{sec:physics}).\looseness=-1

\paragraph{Metrics.}
We score the contacts through which the person performs the task, such as the seat contact when sitting or the hands when pushing, on the same contacts and frames for every method (\cref{tab:main}); a pair for which a method returns no motion counts as not held.
\begin{itemize}
\setlength{\itemsep}{1pt}\setlength{\parskip}{0pt}
\item \textbf{Held}: the contact touches, \ie a sphere of its body part lies within $[-3, 5]$\,mm of the object on its target surface, in at least 70--80\% of its frames, depending on the \mbox{kind of contact.}
\item \textbf{Achieved}: a held contact also meets the criterion of its kind in at least 80\% of its frames: a sitting pelvis rests on the seat with the center of mass over the support, a leaning trunk reclines as the person's does, a resting forearm lies on the armrest, and a pushing or pulling hand acts on the object from the person's side; ``w/ subst.'' also accepts a relaxed resting arm supported elsewhere.
\item \textbf{3\,cm}: a criterion that ignores where the contact lies: the body part comes within 3\,cm of the object.
\item \textbf{Release accuracy}: the share of released contacts that the robot does not reach for.
\item \textbf{Spurious}: contacts on parts of the target that the person never used, counted per pair, and the share of \mbox{pairs without any.}
\item \textbf{Physical plausibility}: penetration of the object and the floor, foot sliding and unsupported frames, self-collision, smoothness and the deviation of the trunk \mbox{from the person's.}
\end{itemize}
Results pool the contacts of all pairs for each kind of contact (sitting, leaning, resting, moving an object, lying and stepping) and average over the six kinds; \suppref{sec:supp_metrics} gives the exact definitions.

\paragraph{Human labels.}
Held and achieved depend on which contacts a task needs and what each of them is for.
To check these, \nAnnotators{} annotators independently labeled the function and the necessity of \nRelations{} contact relations from the test demonstrations, which cover the sources of \nScoredPairs{} of the \nTestPairs{} test pairs.
A relation counts when at least three annotators agree on both labels (Fleiss' $\kappa$~\cite{fleiss1971measuring} of \KappaFunc{} for function and \KappaNec{} for necessity), and we recompute held and achieved on the relations they label as necessary, with their function labels.\looseness=-1

\label{sec:baselines}
\paragraph{Baselines.}
We compare with GMR~\cite{araujo2025gmr}, HOI-Retarget~\cite{shin2026hoiretarget} and OmniRetarget~\cite{yang2025omniretarget}, using their official implementations.
All methods receive the same person motion scaled to the robot and the same target object and object motion.
GMR retargets the body without the object.
HOI-Retarget and OmniRetarget require contact points on the target object, which we transfer from the person's contacts with a generic geometric rule: through corresponding faces when the target keeps the mesh topology of the source, and to the nearest surface point otherwise.

\paragraph{Implementation.}
We use GPT-6.1 Sol~\cite{openai2026gpt61sol} through the Codex CLI~\cite{openai2026codexcli} as both the language and the vision--language model, the pretrained PartField model~\cite{liu2025partfield}, and Kimodo~\cite{rempe2026kimodo} for the G1; the parameters of the method are listed in \suppref{sec:supp_method}.

\subsection{Quantitative results}
\label{sec:main}
\begin{figure}[t]
  \centering
  \includegraphics[width=\linewidth]{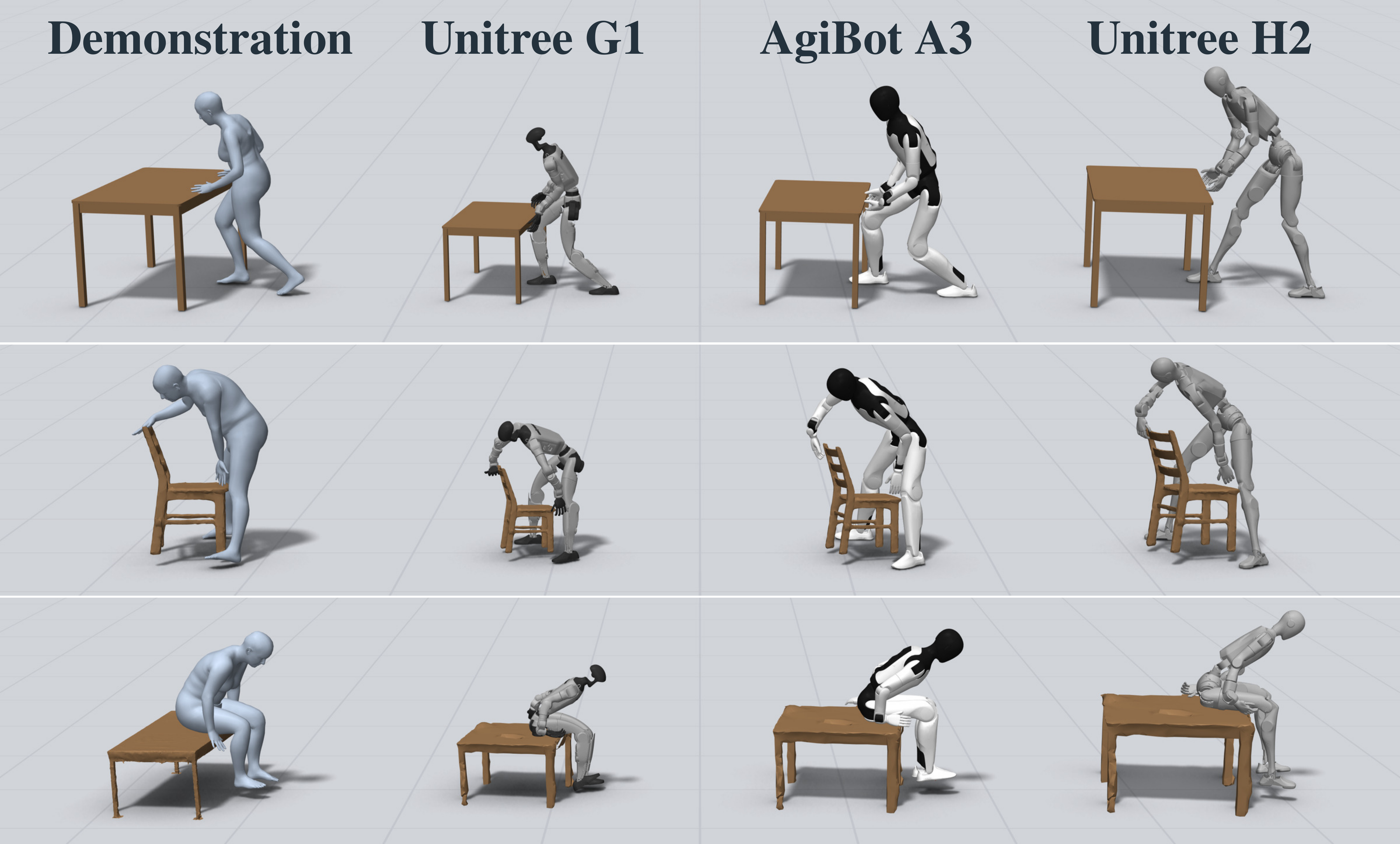}
  \caption{Experiments on different embodiments. Three demonstrations retargeted to a Unitree G1, an AgiBot A3 and a Unitree H2, in scenes scaled to each robot's leg length.}
  \label{fig:embodiments}
\end{figure}

\paragraph{Contacts and function.}
As \cref{tab:main} shows, \textbf{our method holds \OursHeld\% of the contacts and achieves the function of \OursAch\%}, whereas \textbf{the baselines hold at most \BaseHeldMax\%} and achieve at most \HoiAch\%.
The baselines bring the body within 3\,cm of the object for \BaseLooseRange\% of the contacts, two to three times as many as they hold, but rarely establish the contact on the region that serves its function.
Our method leads for every kind of contact and on every dataset (\cref{tab:supp_types,tab:supp_datasets}), and with the annotators' labels it holds \HumOursHeld\% and achieves \HumOursAch\% of the necessary contacts, against at most \HumBaseHeldMax\% held by the baselines.
It also releases contacts most accurately (\RelOurs\% against at most \RelHoi\%) and has the second-fewest spurious contacts, after OmniRetarget.

\paragraph{Unchanged objects and an unseen dataset.}
The gap remains when the object is left unchanged: on the \nEZeroPairs{} test demonstrations paired with their own objects, the baselines hold at most \EZeroBaseHeldMax\% of the contacts, against \EZeroOursHeld\% for ours (\cref{tab:supp_sets}).
On \nIntPairs{} pairs built from the CHAIRS sequences~\cite{jiang2023chairs} of InterAct~\cite{xu2025interact}, a dataset not used during development, our method holds \IntOursHeld\% of the contacts and achieves \IntOursAch\%, while the baselines hold at most \IntBaseHeldMax\% (\cref{tab:supp_interact}).

\paragraph{Physical plausibility.}
The bottom of \cref{tab:main} compares the motions on the \nOmniOut{} test pairs for which every method returns one; OmniRetarget returns none for the other \nOmniFail.
OmniRetarget, which enforces non-penetration and foot sticking as hard constraints, has the least penetration and foot sliding, and our method is second, with a maximum object penetration of \PlObjMax\,mm against \PlObjMaxGmr\,mm for GMR and \PlObjMaxHoi\,mm for HOI-Retarget.
On all other measures our method ranks first: its motions have the fewest unsupported frames and the least self-collision, are the smoothest, with a tenth of the joint jerk of GMR and OmniRetarget, and stay closest to the person's trunk posture.

\subsection{Qualitative results}
\label{sec:qual}
\Cref{fig:qual} shows one test pair for each kind of edit (E1--E5) and a close-up of a hand contact.
Our method holds the key contact under every edit, whereas the baselines hold it in one case only, HOI-Retarget on the scaled clothes rack (E1), and elsewhere touch the target in at most 45\% of the frames.
When the seat is raised (E4), for instance, no baseline holds the seat contact, while our method sits on the seat with its legs hanging.
\Cref{fig:supp_qual} gives further examples for five kinds of contact.\looseness=-1

\subsection{Ablations}
\label{sec:ablation}
\begin{table}[t]
  \centering
  \small
  \setlength{\tabcolsep}{4pt}
  \begin{tabular}{@{}lcc@{}}
    \toprule
    Variant & Held\,/\,Ach. & Lost\,/\,gained \\
    \midrule
    Full method & \AblFullH\,/\,\AblFullA & -- \\
    Other random seed & \AblSeedH\,/\,\AblSeedA & \AblSeedLost\,/\,\AblSeedGain \\
    \midrule
    w/o functional labels & \AblNoFOneH\,/\,\AblNoFOneA & \AblNoFOneLost\,/\,\AblNoFOneGain \\
    w/o semantic layer & \AblGeomH\,/\,\AblGeomA & \AblGeomLost\,/\,\AblGeomGain \\
    w/o part-function gate & \AblNoFTwoH\,/\,\AblNoFTwoA & \AblNoFTwoLost\,/\,\AblNoFTwoGain \\
    w/o function-aware verification & \AblNoFbkH\,/\,\AblNoFbkA & \AblNoFbkLost\,/\,\AblNoFbkGain \\
    \bottomrule
  \end{tabular}
  \caption{Ablations on the test set: contacts held / functions achieved (\%) and contacts lost / gained relative to the full method. All rows run the retargeting stage without completion.}
  \label{tab:ablation}
\end{table}
\begin{table}[t]
  \centering
  \small
  \setlength{\tabcolsep}{4pt}
  \begin{tabular}{@{}lccccc@{}}
    \toprule
    Method & Success & Task & Contact & $E_\mathrm{rel}$ & $E_\mathrm{glob}$ \\
    \midrule
    GMR & \textbf{\PhysGmrSucc} & \PhysGmrTask & \PhysGmrContact & \PhysGmrErr & \PhysGmrGlobErr \\
    HOI-Retarget & \PhysHoiSucc & \PhysHoiTask & \PhysHoiContact & \PhysHoiErr & \textbf{\PhysHoiGlobErr} \\
    OmniRetarget & \PhysOmniSucc & \PhysOmniTask & \PhysOmniContact & \PhysOmniErr & \PhysOmniGlobErr \\
    Ours & \textbf{\PhysOursSucc} & \textbf{\PhysOursTask} & \textbf{\PhysOursContact} & \textbf{\PhysOursErr} & \PhysOursGlobErr \\
    \bottomrule
  \end{tabular}
  \caption{Physics-based tracking on the \nPhysPairs{} test pairs: success rate, task completion and contact rate (task contacts kept; \%), and pose error (mm) after aligning the anchor body ($E_\mathrm{rel}$) and tracking error in the world frame ($E_\mathrm{glob}$), both on the \nPhysCommon{} pairs for which every method returns a motion.}
  \label{tab:physics}
\end{table}

\paragraph{Semantic layer.}
Each variant of \cref{tab:ablation} switches off one component of the retargeting stage, which all rows run without completion.
Without the language model's functional labels, the importance of every contact comes from physics alone, and the method loses \AblNoFOneLost{} of the contacts that the full method holds and gains \AblNoFOneGain{}; merely changing the random seed loses \AblSeedLost{} and gains \AblSeedGain{} (\cref{tab:ablation}).
Achieved drops from \AblFullA\% to \AblNoFOneA\%, most for sitting (\AblFullSitA\% to \AblNoFOneSitA\%) and lying (\AblFullLieA\% to \AblNoFOneLieA\%), where the load alone does not reveal which contact defines the task.
Removing the whole semantic layer has a similar effect (\AblGeomLost{} lost, \AblGeomGain{} gained), so the functional labels carry most of its contribution.
Function-aware verification is triggered on \nAblOuterPairs{} test pairs and revises the motion of \nAblFbkChanged{} of them; without it, the method loses \AblNoFbkLost{} contacts and gains \AblNoFbkGain{}.
\suppref{sec:supp_results} breaks all ablations down by contact type.\looseness=-1

\paragraph{Contact-first selection and sphere selection.}
We ablate the two contact-first choices of the solver on \nAblFlipPairs{} training pairs whose result is sensitive to the random seed, with three seeds each.
The first variant ranks the candidate solutions by their objective value instead of the contacts they hold, without the extra initializations that follow a lost contact, and the second fixes the sphere of each contact before solving, as REACT~\cite{shibata2026react} does, instead of re-selecting it.
The full solver holds \AblFlipRefTask{} task-defining contacts in total, against \AblFlipVZeroTask{} and \AblFlipVFiveTask{} for the two variants, and its task-defining contacts change with the seed on \AblFlipRefPairs{} pair, against \AblFlipVZeroPairs{} and \AblFlipVFivePairs.
Deciding both choices by the contacts thus keeps more of the contacts that define the task and makes the result more stable (\suppref{sec:supp_results}).\looseness=-1

\subsection{Physical executability}
\label{sec:physics}

To test whether the retargeted motions can be executed, we train a tracking policy for every motion of every method in mjlab~\cite{zakka2026mjlab}, following the motion-tracking task of BeyondMimic~\cite{liao2026beyondmimic}, on all \nPhysPairs{} test pairs, with the same reward, training budget and evaluation under domain randomization for all methods.
The policy is rewarded for touching the object with the body chains of the task contacts, the contacts scored in \cref{tab:main}, which are the same for all methods.
A run succeeds if tracking never terminates, and it completes the task if it also keeps every task contact pressing on the object in at least 70\% of the contact's frames; the contact rate is the share of task contacts kept in this way, averaged over the kinds of contact (details in \suppref{sec:supp_physics}).
Policies track our motions and those of GMR with the highest success rate, and our motions complete the task most often, keep the most task contacts and have the lowest pose error relative to the anchor body (\cref{tab:physics}).
In simulation they also hold sitting and resting contacts far more often than those of any baseline, \PhysOursSit\% and \PhysOursRest\% against at most \PhysGmrSit\% and \PhysGmrRest\%; \suppref{sec:supp_physics} reports every contact type.\looseness=-1

\paragraph{Real robot.}
We further execute four retargeted motions on a real Unitree G1 (\cref{fig:real}).
The robot sits on an armchair and rests its arms on the armrests, sits on a chair and leans back, sits on a flight case, and gets onto a high stool.

\paragraph{Other embodiments.}
The same pipeline, with its parameters scaled to the size of the robot, retargets the demonstrations to an AgiBot A3 and a Unitree H2, humanoids of different heights and proportions (\cref{fig:embodiments}); \cref{fig:supp_scale} shows the three robots on objects of several sizes.

\section{Conclusion}
\label{sec:conclusion}

We presented function-aware retargeting, which transfers what each contact of a human--object interaction is for rather than where it lies.
It represents the interaction as a contact program, binds every contact to the region of a new object that serves the same function, and realizes, verifies and completes the motion with a contact-first whole-body optimization.
Across \nDatasets{} datasets and edited objects, our method holds and achieves far more contacts than geometry-preserving retargeters, and its motions are the easiest to execute in physics simulation.
The retargeted motions form a dataset of humanoid interactions that grows with the human data, which makes interaction learning scalable.

\paragraph{Limitations.}
Our method keeps the timing and the object motion of the demonstration, and its optimization is kinematic, so dynamic feasibility is established afterwards by tracking in simulation; it also relies on language models for the function of contacts and object parts.
\suppref{sec:supp_limit} discusses these limitations and shows failure cases.

{
    \small
    \bibliographystyle{ieeenat_fullname}
    \bibliography{main}

@String(CVPR= {IEEE Conf. Comput. Vis. Pattern Recog.})

@String(ICCV= {Int. Conf. Comput. Vis.})

@String(ECCV= {Eur. Conf. Comput. Vis.})

@String(TOG= {ACM Trans. Graph.})

@String(ICLR = {Int. Conf. Learn. Represent.})

@String(CGF  = {Comput. Graph. Forum})

@String(CVPR  = {CVPR})

@String(ICCV  = {ICCV})

@String(ECCV  = {ECCV})

@String(TOG   = {ACM TOG})

@String(ICLR  = {ICLR})

@String(ICRA  = {ICRA})

@String(CORL  = {CoRL})

@String(IROS  = {IROS})

@String(RSS   = {RSS})

@inproceedings{he2024omnih2o,
  title     = {{OmniH2O}: Universal and Dexterous Human-to-Humanoid Whole-Body Teleoperation and Learning},
  author    = {He, Tairan and Luo, Zhengyi and He, Xialin and Xiao, Wenli and Zhang, Chong and Zhang, Weinan and Kitani, Kris M. and Liu, Changliu and Shi, Guanya},
  booktitle = CORL,
  pages     = {1516--1540},
  year      = {2024}
}

@inproceedings{fu2024humanplus,
  title     = {{HumanPlus}: Humanoid Shadowing and Imitation from Humans},
  author    = {Fu, Zipeng and Zhao, Qingqing and Wu, Qi and Wetzstein, Gordon and Finn, Chelsea},
  booktitle = CORL,
  pages     = {2828--2844},
  year      = {2024}
}

@inproceedings{ze2025twist,
  title     = {{TWIST}: Teleoperated Whole-Body Imitation System},
  author    = {Ze, Yanjie and Chen, Zixuan and Ara{\'u}jo, Jo{\~a}o Pedro and Cao, Zi-ang and Peng, Xue Bin and Wu, Jiajun and Liu, C. Karen},
  booktitle = CORL,
  pages     = {2143--2154},
  year      = {2025}
}

@inproceedings{bhatnagar2022behave,
  title     = {{BEHAVE}: Dataset and Method for Tracking Human Object Interactions},
  author    = {Bhatnagar, Bharat Lal and Xie, Xianghui and Petrov, Ilya A. and Sminchisescu, Cristian and Theobalt, Christian and Pons-Moll, Gerard},
  booktitle = CVPR,
  pages     = {15914--15925},
  year      = {2022}
}

@article{li2023omomo,
  title   = {Object Motion Guided Human Motion Synthesis},
  author  = {Li, Jiaman and Wu, Jiajun and Liu, C. Karen},
  journal = TOG,
  volume  = {42},
  number  = {6},
  year    = {2023}
}

@inproceedings{zhang2023neuraldome,
  title     = {{NeuralDome}: A Neural Modeling Pipeline on Multi-View Human-Object Interactions},
  author    = {Zhang, Juze and Luo, Haimin and Yang, Hongdi and Xu, Xinru and Wu, Qianyang and Shi, Ye and Yu, Jingyi and Xu, Lan and Wang, Jingya},
  booktitle = CVPR,
  pages     = {8834--8845},
  year      = {2023}
}

@inproceedings{zhao2024imhd,
  title     = {{I'M HOI}: Inertia-Aware Monocular Capture of {3D} Human-Object Interactions},
  author    = {Zhao, Chengfeng and Zhang, Juze and Du, Jiashen and Shan, Ziwei and Wang, Junye and Yu, Jingyi and Wang, Jingya and Xu, Lan},
  booktitle = CVPR,
  pages     = {729--741},
  year      = {2024}
}

@inproceedings{jiang2024trumans,
  title     = {Scaling Up Dynamic Human-Scene Interaction Modeling},
  author    = {Jiang, Nan and Zhang, Zhiyuan and Li, Hongjie and Ma, Xiaoxuan and Wang, Zan and Chen, Yixin and Liu, Tengyu and Zhu, Yixin and Huang, Siyuan},
  booktitle = CVPR,
  pages     = {1737--1747},
  year      = {2024}
}

@inproceedings{kim2025parahome,
  title     = {{ParaHome}: Parameterizing Everyday Home Activities Towards {3D} Generative Modeling of Human-Object Interactions},
  author    = {Kim, Jeonghwan and Kim, Jisoo and Na, Jeonghyeon and Joo, Hanbyul},
  booktitle = CVPR,
  pages     = {1816--1828},
  year      = {2025}
}

@inproceedings{lu2025humoto,
  title     = {{HUMOTO}: A {4D} Dataset of Mocap Human Object Interactions},
  author    = {Lu, Jiaxin and Huang, Chun-Hao Paul and Bhattacharya, Uttaran and Huang, Qixing and Zhou, Yi},
  booktitle = ICCV,
  pages     = {10886--10897},
  year      = {2025}
}

@inproceedings{araujo2025gmr,
  title     = {Retargeting Matters: General Motion Retargeting for Humanoid Motion Tracking},
  author    = {Ara{\'u}jo, Jo{\~a}o Pedro and Ze, Yanjie and Xu, Pei and Wu, Jiajun and Liu, C. Karen},
  booktitle = ICRA,
  pages     = {6097--6104},
  year      = {2026}
}

@inproceedings{yang2025omniretarget,
  title     = {{OmniRetarget}: Interaction-Preserving Data Generation for Humanoid Whole-Body Loco-Manipulation and Scene Interaction},
  author    = {Yang, Lujie and Huang, Xiaoyu and Wu, Zhen and Kanazawa, Angjoo and Abbeel, Pieter and Sferrazza, Carmelo and Liu, C. Karen and Duan, Rocky and Shi, Guanya},
  booktitle = ICRA,
  pages     = {11691--11698},
  year      = {2026}
}

@article{shin2026hoiretarget,
  title   = {{HOI-Retarget}: Contact-Centric Retargeting for Human-Object Interaction},
  author  = {Shin, Jihwan and L{\'o}pez Escoriza, Adri{\`a} and He, Junzhe and Heyrman, Matthias and Hutter, Marco},
  journal = {arXiv preprint arXiv:2609.34674},
  year    = {2026}
}

@article{cao2026umr,
  title   = {Unified Motion Retargeting for Humanoids with Learned Point Cloud Correspondence},
  author  = {Cao, Hanyang and Fang, Yuetong and Kwon, Taesoo and Yu, Runyi and Ma, Ji and Tan, Jing and Zhou, Yangchen and Du, Baoze and Gu, Yi and Gao, Yukang and Dai, Ruoli and Han, Lei and Xu, Renjing},
  journal = {arXiv preprint arXiv:2609.02134},
  year    = {2026}
}

@article{loper2015smpl,
  title   = {{SMPL}: A Skinned Multi-Person Linear Model},
  author  = {Loper, Matthew and Mahmood, Naureen and Romero, Javier and Pons-Moll, Gerard and Black, Michael J.},
  journal = TOG,
  volume  = {34},
  number  = {6},
  year    = {2015}
}

@inproceedings{pavlakos2019smplx,
  title     = {Expressive Body Capture: {3D} Hands, Face, and Body from a Single Image},
  author    = {Pavlakos, Georgios and Choutas, Vasileios and Ghorbani, Nima and Bolkart, Timo and Osman, Ahmed A. A. and Tzionas, Dimitrios and Black, Michael J.},
  booktitle = CVPR,
  pages     = {10967--10977},
  year      = {2019}
}

@inproceedings{liu2025partfield,
  title     = {{PartField}: Learning {3D} Feature Fields for Part Segmentation and Beyond},
  author    = {Liu, Minghua and Uy, Mikaela Angelina and Xiang, Donglai and Su, Hao and Fidler, Sanja and Sharp, Nicholas and Gao, Jun},
  booktitle = ICCV,
  pages     = {9704--9715},
  year      = {2025}
}

@misc{vayer2019fgw,
      title={Optimal Transport for structured data with application on graphs}, 
      author={Titouan Vayer and Laetitia Chapel and Rémi Flamary and Romain Tavenard and Nicolas Courty},
      year={2019},
      eprint={1805.09114},
      archivePrefix={arXiv},
      primaryClass={stat.ML},
      url={https://arxiv.org/abs/1805.09114}, 
}

@inproceedings{vincentcuaz2022srgw,
  title     = {Semi-relaxed {Gromov-Wasserstein} Divergence with Applications on Graphs},
  author    = {Vincent-Cuaz, C{\'e}dric and Flamary, R{\'e}mi and Corneli, Marco and Vayer, Titouan and Courty, Nicolas},
  booktitle = ICLR,
  year      = {2022}
}

@article{ho2010interaction,
  title   = {Spatial Relationship Preserving Character Motion Adaptation},
  author  = {Ho, Edmond S. L. and Komura, Taku and Tai, Chiew-Lan},
  journal = TOG,
  volume  = {29},
  number  = {4},
  year    = {2010}
}

@article{goulart2026clarabel,
  title   = {Clarabel: An Interior-Point Solver for Conic Programs with Quadratic Objectives},
  author  = {Goulart, Paul J. and Chen, Yuwen},
  journal = {Mathematical Programming Computation},
  year    = {2026}
}

@article{rempe2026kimodo,
  title   = {Kimodo: Scaling Controllable Human Motion Generation},
  author  = {Rempe, Davis and Petrovich, Mathis and Yuan, Ye and Zhang, Haotian and Peng, Xue Bin and Jiang, Yifeng and Wang, Tingwu and Iqbal, Umar and Minor, David and de Ruyter, Michael and Li, Jiefeng and Tessler, Chen and Lim, Edy and Jeong, Eugene and Wu, Sam and Hassani, Ehsan and Huang, Michael and Yu, Jin-Bey and Chung, Chaeyeon and Song, Lina and Dionne, Olivier and Kautz, Jan and Yuen, Simon and Fidler, Sanja},
  journal = {arXiv preprint arXiv:2603.15546},
  year    = {2026}
}

@article{liao2026beyondmimic,
  title   = {{BeyondMimic}: From Motion Tracking to Versatile Humanoid Control via Guided Diffusion},
  author  = {Liao, Qiayuan and Truong, Takara E. and Huang, Xiaoyu and Gao, Yuman and Tevet, Guy and Sreenath, Koushil and Liu, C. Karen},
  journal = {Science Robotics},
  volume  = {11},
  number  = {117},
  year    = {2026}
}

@article{peng2018deepmimic,
  title   = {{DeepMimic}: Example-Guided Deep Reinforcement Learning of Physics-Based Character Skills},
  author  = {Peng, Xue Bin and Abbeel, Pieter and Levine, Sergey and van de Panne, Michiel},
  journal = TOG,
  volume  = {37},
  number  = {4},
  year    = {2018}
}

@inproceedings{luo2023phc,
  title     = {Perpetual Humanoid Control for Real-time Simulated Avatars},
  author    = {Luo, Zhengyi and Cao, Jinkun and Winkler, Alexander and Kitani, Kris and Xu, Weipeng},
  booktitle = ICCV,
  pages     = {10861--10870},
  year      = {2023}
}

@inproceedings{he2024h2o,
  title     = {Learning Human-to-Humanoid Real-Time Whole-Body Teleoperation},
  author    = {He, Tairan and Luo, Zhengyi and Xiao, Wenli and Zhang, Chong and Kitani, Kris and Liu, Changliu and Shi, Guanya},
  booktitle = IROS,
  pages     = {8944--8951},
  year      = {2024}
}

@inproceedings{cheng2024exbody,
  title     = {Expressive Whole-Body Control for Humanoid Robots},
  author    = {Cheng, Xuxin and Ji, Yandong and Chen, Junming and Yang, Ruihan and Yang, Ge and Wang, Xiaolong},
  booktitle = RSS,
  year      = {2024}
}

@inproceedings{he2025asap,
  title     = {{ASAP}: Aligning Simulation and Real-World Physics for Learning Agile Humanoid Whole-Body Skills},
  author    = {He, Tairan and Gao, Jiawei and Xiao, Wenli and Zhang, Yuanhang and Wang, Zi and Wang, Jiashun and Luo, Zhengyi and He, Guanqi and Sobanbabu, Nikhil and Pan, Chaoyi and Yi, Zeji and Qu, Guannan and Kitani, Kris and Hodgins, Jessica K. and Fan, Linxi and Zhu, Yuke and Liu, Changliu and Shi, Guanya},
  booktitle = RSS,
  year      = {2025}
}

@inproceedings{xu2025intermimic,
  title     = {{InterMimic}: Towards Universal Whole-Body Control for Physics-Based Human-Object Interactions},
  author    = {Xu, Sirui and Ling, Hung Yu and Wang, Yu-Xiong and Gui, Liang-Yan},
  booktitle = CVPR,
  pages     = {12266--12277},
  year      = {2025}
}

@article{zhao2025resmimic,
  title   = {{ResMimic}: From General Motion Tracking to Humanoid Whole-body Loco-Manipulation via Residual Learning},
  author  = {Zhao, Siheng and Ze, Yanjie and Wang, Yue and Liu, C. Karen and Abbeel, Pieter and Shi, Guanya and Duan, Rocky},
  journal = {arXiv preprint arXiv:2510.05070},
  year    = {2025}
}

@article{weng2025hdmi,
  title   = {{HDMI}: Learning Interactive Humanoid Whole-Body Control from Human Videos},
  author  = {Weng, Haoyang and Li, Yitang and Sobanbabu, Nikhil and Wang, Zihan and Luo, Zhengyi and He, Tairan and Ramanan, Deva and Shi, Guanya},
  journal = {arXiv preprint arXiv:2509.16757},
  year    = {2025}
}

@inproceedings{allshire2025videomimic,
  title     = {Visual Imitation Enables Contextual Humanoid Control},
  author    = {Allshire, Arthur and Choi, Hongsuk and Zhang, Junyi and McAllister, David and Zhang, Anthony and Kim, Chung Min and Darrell, Trevor and Abbeel, Pieter and Malik, Jitendra and Kanazawa, Angjoo},
  booktitle = CORL,
  pages     = {794--815},
  year      = {2025}
}

@article{li2026contactmimic,
  title   = {{ContactMimic}: Humanoid Object Interaction via Contact Control},
  author  = {Li, Xinyao and He, Xialin and Dong, Runpei and Gupta, Saurabh},
  journal = {arXiv preprint arXiv:2607.08742},
  year    = {2026}
}

@article{cao2026weave,
  title   = {Weave: Learning Whole-Body Dexterous Loco-Manipulation from Human-Object Interactions},
  author  = {Cao, Liu and Wu, Xingze and Cui, Jingzhi and Xu, Botian and Pei, Mingzhi and Chen, Ruoqu and Xu, Mengdi},
  journal = {arXiv preprint arXiv:2609.16683},
  year    = {2026}
}

@article{chen2026scenebot,
  title   = {{SceneBot}: Contact-Prompted General Humanoid Whole Body Tracking with Scene-Interaction},
  author  = {Chen, Sirui and Zhao, Shibo and Wu, Zhen and Li, Jiaman and Shi, Guanya and Liu, C. Karen},
  journal = {arXiv preprint arXiv:2606.27581},
  year    = {2026}
}

@inproceedings{gleicher1998retargetting,
  title     = {Retargetting Motion to New Characters},
  author    = {Gleicher, Michael},
  booktitle = {SIGGRAPH},
  pages     = {33--42},
  year      = {1998}
}

@inproceedings{villegas2021contact,
  title     = {Contact-Aware Retargeting of Skinned Motion},
  author    = {Villegas, Ruben and Ceylan, Duygu and Hertzmann, Aaron and Yang, Jimei and Saito, Jun},
  booktitle = ICCV,
  pages     = {9700--9709},
  year      = {2021}
}

@article{cheynel2025reconform,
  title   = {{ReConForM}: Real-time Contact-aware Motion Retargeting for more Diverse Character Morphologies},
  author  = {Cheynel, Th{\'e}o and Rossi, Thomas and Bellot-Gurlet, Baptiste and Rohmer, Damien and Cani, Marie-Paule},
  journal = CGF,
  volume  = {44},
  number  = {2},
  year    = {2025}
}

@article{choi2026space,
  title   = {Skinned Motion Retargeting with Spatially Adaptive Interaction Guidance},
  author  = {Choi, Soojin and Hong, Seokhyeon and Kim, Chaelin and Nam, Junghyun and Jeon, Junhyuk and Noh, Junyong},
  journal = TOG,
  volume  = {45},
  number  = {4},
  year    = {2026}
}

@article{kalaria2026vicar,
  title   = {{VICAR}: Video Imitation with Contact-Aware Retargeting for Humanoid Interactive Skills},
  author  = {Kalaria, Dvij and Zhang, Bike and Sastry, S. Shankar},
  journal = {arXiv preprint arXiv:2610.13079},
  year    = {2026}
}

@article{shi2026str,
  title   = {Motion Retargeting with Spatiotemporal Preferences for Humanoid Loco-Manipulation},
  author  = {Shi, Xiongbo and Du, Shihang and Yu, Zongyou and Lin, Ziyu and Zhou, Ao and Zhang, Xudong and Zhang, Haodong and Zhao, Junqiao and Chen, Guang},
  journal = {arXiv preprint arXiv:2610.30540},
  year    = {2026}
}

@article{besset2026otretarget,
  title   = {{OTRetarget}: Joint Robot and Object Motion Retargeting via Optimal Transport},
  author  = {Besset, Guillaume and Carn, Erwann and Carecchio, Timoth{\'e}e and Tordjman-Levavasseur, Valentin and Schramm, Fabian and de Mont-Marin, Yann and Carpentier, Justin and Sathya, Ajay Suresha},
  journal = {arXiv preprint arXiv:2609.36602},
  year    = {2026}
}

@inproceedings{shibata2026react,
  title     = {{VLM}-Guided Contact Retargeting and Generative Partner Modeling for Humanoid-Human Interaction},
  author    = {Shibata, Yuto and Amaya, Kotaro and Yamazaki, Kashu and Jayanti, Lalit and Aoki, Yoshimitsu and Isogawa, Mariko and Fragkiadaki, Katerina},
  booktitle = CORL,
  year      = {2026}
}

@inproceedings{lai2021functional,
  title     = {The Functional Correspondence Problem},
  author    = {Lai, Zihang and Purushwalkam, Senthil and Gupta, Abhinav},
  booktitle = ICCV,
  pages     = {15752--15761},
  year      = {2021}
}

@inproceedings{simeonov2022ndf,
  title     = {Neural Descriptor Fields: {SE}(3)-Equivariant Object Representations for Manipulation},
  author    = {Simeonov, Anthony and Du, Yilun and Tagliasacchi, Andrea and Tenenbaum, Joshua B. and Rodriguez, Alberto and Agrawal, Pulkit and Sitzmann, Vincent},
  booktitle = ICRA,
  pages     = {6394--6400},
  year      = {2022}
}

@inproceedings{ichter2022saycan,
  title     = {Do As {I} Can, Not As {I} Say: Grounding Language in Robotic Affordances},
  author    = {Ichter, Brian and Brohan, Anthony and Chebotar, Yevgen and others},
  booktitle = CORL,
  pages     = {287--318},
  year      = {2022}
}

@inproceedings{huang2022innermonologue,
  title     = {Inner Monologue: Embodied Reasoning through Planning with Language Models},
  author    = {Huang, Wenlong and Xia, Fei and Xiao, Ted and Chan, Harris and Liang, Jacky and Florence, Pete and Zeng, Andy and Tompson, Jonathan and Mordatch, Igor and Chebotar, Yevgen and Sermanet, Pierre and Jackson, Tomas and Brown, Noah and Luu, Linda and Levine, Sergey and Hausman, Karol and Ichter, Brian},
  booktitle = CORL,
  pages     = {1769--1782},
  year      = {2022}
}

@inproceedings{huang2023voxposer,
  title     = {{VoxPoser}: Composable {3D} Value Maps for Robotic Manipulation with Language Models},
  author    = {Huang, Wenlong and Wang, Chen and Zhang, Ruohan and Li, Yunzhu and Wu, Jiajun and Fei-Fei, Li},
  booktitle = CORL,
  pages     = {540--562},
  year      = {2023}
}

@inproceedings{huang2024rekep,
  title     = {{ReKep}: Spatio-Temporal Reasoning of Relational Keypoint Constraints for Robotic Manipulation},
  author    = {Huang, Wenlong and Wang, Chen and Li, Yunzhu and Zhang, Ruohan and Fei-Fei, Li},
  booktitle = CORL,
  pages     = {4573--4602},
  year      = {2024}
}

@inproceedings{xiao2024unihsi,
  title     = {Unified Human-Scene Interaction via Prompted Chain-of-Contacts},
  author    = {Xiao, Zeqi and Wang, Tai and Wang, Jingbo and Cao, Jinkun and Zhang, Wenwei and Dai, Bo and Lin, Dahua and Pang, Jiangmiao},
  booktitle = ICLR,
  year      = {2024}
}

@inproceedings{hassan2021samp,
  title     = {Stochastic Scene-Aware Motion Prediction},
  author    = {Hassan, Mohamed and Ceylan, Duygu and Villegas, Ruben and Saito, Jun and Yang, Jimei and Zhou, Yi and Black, Michael J.},
  booktitle = ICCV,
  pages     = {11354--11364},
  year      = {2021}
}

@inproceedings{zhang2022couch,
  title     = {{COUCH}: Towards Controllable Human-Chair Interactions},
  author    = {Zhang, Xiaohan and Bhatnagar, Bharat Lal and Starke, Sebastian and Guzov, Vladimir and Pons-Moll, Gerard},
  booktitle = ECCV,
  pages     = {518--535},
  year      = {2022}
}

@inproceedings{li2024chois,
  title     = {Controllable Human-Object Interaction Synthesis},
  author    = {Li, Jiaman and Clegg, Alexander and Mottaghi, Roozbeh and Wu, Jiajun and Puig, Xavier and Liu, C. Karen},
  booktitle = ECCV,
  pages     = {54--72},
  year      = {2024}
}

@article{zakka2026mjlab,
  title   = {mjlab: A Lightweight Framework for {GPU}-Accelerated Robot Learning},
  author  = {Zakka, Kevin and Liao, Qiayuan and Yi, Brent and Le Lay, Louis and Sreenath, Koushil and Abbeel, Pieter},
  journal = {arXiv preprint arXiv:2601.22074},
  year    = {2026}
}

@inproceedings{xu2025interact,
  title     = {{InterAct}: Advancing Large-Scale Versatile {3D} Human-Object Interaction Generation},
  author    = {Xu, Sirui and Li, Dongting and Zhang, Yucheng and Xu, Xiyan and Long, Qi and Wang, Ziyin and others},
  booktitle = CVPR,
  year      = {2025}
}

@inproceedings{jiang2023chairs,
  title     = {Full-Body Articulated Human-Object Interaction},
  author    = {Jiang, Nan and Liu, Tengyu and Cao, Zhexuan and Cui, Jieming and Zhang, Zhiyuan and Chen, Yixin and Wang, He and Zhu, Yixin and Huang, Siyuan},
  booktitle = ICCV,
  year      = {2023}
}

@article{fleiss1971measuring,
  title={Measuring nominal scale agreement among many raters.},
  author={Fleiss, Joseph L},
  journal={Psychological bulletin},
  volume={76},
  number={5},
  pages={378--382},
  year={1971},
  publisher={American Psychological Association}
}

@inproceedings{todorov2012mujoco,
  title={MuJoCo: A physics engine for model-based control},
  author={Todorov, Emanuel and Erez, Tom and Tassa, Yuval},
  booktitle={2012 IEEE/RSJ International Conference on Intelligent Robots and Systems},
  pages={5026--5033},
  year={2012},
  organization={IEEE},
  doi={10.1109/IROS.2012.6386109}
}

@misc{schulman2017proximalpolicyoptimizationalgorithms,
      title={Proximal Policy Optimization Algorithms}, 
      author={John Schulman and Filip Wolski and Prafulla Dhariwal and Alec Radford and Oleg Klimov},
      year={2017},
      eprint={1707.06347},
      archivePrefix={arXiv},
      primaryClass={cs.LG},
      url={https://arxiv.org/abs/1707.06347}, 
}

@misc{openai2026gpt61sol,
  author       = {{OpenAI}},
  title        = {{Addendum to GPT-6 Astra System Card: GPT-6.1 Sol}},
  year         = {2026},
  howpublished = {\url{https://deploymentsafety.openai.com/gpt-6-1-sol}},
  note         = {Accessed: 2026-11-17}
}

@misc{openai2026codexcli,
  author       = {{OpenAI}},
  title        = {{Codex CLI}},
  year         = {2026},
  howpublished = {\url{https://github.com/openai/codex/releases/tag/rust-v0.160.0}},
  note         = {Version 0.160.0. Accessed: 2026-11-17}
}

@misc{openai2026gpt6astra,
  author       = {{OpenAI}},
  title        = {{GPT-6 Astra System Card}},
  year         = {2026},
  howpublished = {\url{https://deploymentsafety.openai.com/gpt-6-astra}},
  note         = {Accessed: 2026-11-17}
}

@misc{mujocowarp_repository,
  author = {{Google DeepMind}},
  title  = {{MuJoCo Warp (MJWarp)}},
  year   = {2026},
  url    = {https://mujoco.readthedocs.io/en/stable/mjwarp/},
  note   = {URL \url{https://mujoco.readthedocs.io/en/stable/mjwarp/}. Software documentation}
}

@misc{ioannidis2026primoretarget,
  title={{PriMoRetarget}: Humanoid Motion Transfer Through Prioritized Motion Retargeting},
  author={Ioannidis, Nicholas and Yang, Dun and Smith, Max and Vu, Tue and Zhang, Ziyu and Agha, Ali and Omidshafiei, Shayegan and Peng, Xue Bin},
  year={2026},
  eprint={2610.12642},
  archivePrefix={arXiv}
}
}

\clearpage
\twocolumn[\centering\Large\textbf{Appendix}\\\vspace{1.0em}]
\appendix

\section{Benchmark}
\label{sec:supp_data}
\paragraph{Sources.}
We use single-object, whole-body interactions without finger manipulation.
BEHAVE contributes sitting on chairs, stools and tables, leaning on tables and handling boxes; OMOMO carrying and moving objects at waist height, such as boxes, chairs, monitors, mops, vacuum cleaners and floor lamps; HODome standing on a chair, lying on a low table, leaning back on a sofa armrest and mounting a tall table with the hands; HUMOTO lifting and flipping tables, righting a fallen chair, sitting on low chairs, leaning on a table and pushing a cart; IMHD free motions on a ladder-back chair, lifting or pushing a suitcase and picking up a baseball bat; ParaHome dragging a chair and pulling it out before sitting down; and TRUMANS lying on beds and sofas and opening and closing doors, drawers and appliances.
Bodies are fitted with SMPL or SMPL-X~\cite{loper2015smpl,pavlakos2019smplx}; OMOMO is refitted with SMPL-X, and sources that provide joints only are fitted by joint matching.
All datasets are licensed for non-commercial research.

\paragraph{Cleaning.}
We audit every source for interpenetration between the person and the object, floating, foot contact with the ground, object teleports, other objects in the scene, and overlaps between the person and an edited target at the start.
Generic rules then repair them, for example by freezing static objects, correcting foot sliding, lifting objects that lie below the ground, planting standing feet, moving hands and forearms out of the object, and lowering a floating pelvis onto the seat.
These rules reduce the frames with more than 3\,cm of interpenetration from 4603 to 544 and remove all object teleports.
A source is excluded when a body chain sinks more than 6\,cm into the object in at least 10\% of its frames, as happens for deformable objects fitted as rigid ones (32 BEHAVE pairs).

\paragraph{Edits.}
Objects are normalized with $z$ up and their base at $z=0$, and part labels (seat, backrest, armrest, step) come from hand-written rules.
Objects are edited by anisotropic scaling (E1: uniform $\times0.8$ or $\times1.25$, wider, narrower or deeper), by removing the backrest or the armrests (E2), by adding a backrest, armrests or a footrest (E3), by scaling the height of the seat, the support surface or the object by $0.7$ or $1.4$ (E4), or by replacing the object with another one of the same function (E5), placed with its support surface at the height of the person's load-bearing contact.
E2 and E3 apply to seats; E1, E4 and E5 apply to all objects, including those that are pushed, carried or opened.
Moving objects are scaled uniformly by $0.8$ or $1.25$ and follow the source trajectory; for objects carried in OMOMO, the height of the trajectory is scaled about the resting height by the ratio of robot to human height.
Edits that are geometrically invalid are excluded: of the 148 test pairs, one leaves no clearance between the person and the target at the start, two E5 replacements are invalid and one bed has no headboard to remove, leaving \nTestPairs{}.

\paragraph{Split.}
Pairs are split by source sequence, such that every object type has at least one training source and every dataset appears in both sets.
The unchanged-object pairs (E0) use the \nEZeroPairs{} test sources.
The benchmark also includes people pushing, pulling, dragging and lifting furniture and bins from HUMOTO and opening and closing doors, drawers, cabinets, appliances and laptops from TRUMANS, with the edits E1, E4 and E5.

\section{Metrics}
\label{sec:supp_metrics}
\paragraph{Scored contacts.}
The tables score the task contacts: the task-defining seat contacts of the pelvis and thighs (sit), the contacts of the back (lean), the contacts of the upper arms, forearms and hands of any importance, which count as push or pull when they move the object and as rest otherwise, and the task-defining contacts of the feet on an object (step).
Seat contacts are split into sitting and leaning by the share of the body weight that the person puts on the seat, from the static analysis of the demonstration; a seat contact without a pelvis row counts as leaning.
Contacts of lying sequences keep the rules of sitting or leaning and are reported as lying.

\begin{figure*}[t]
  \centering
  \includegraphics[width=\linewidth]{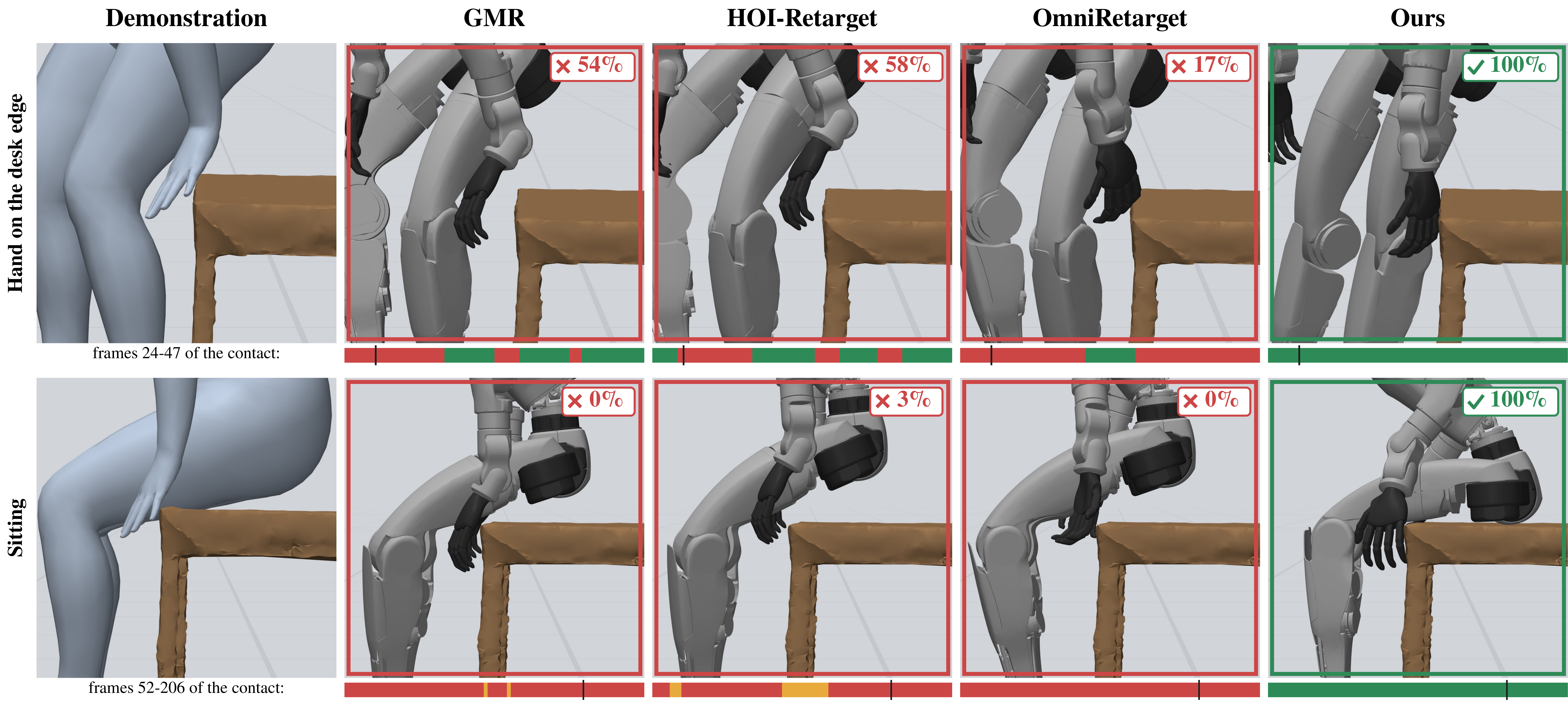}
  \caption{How a contact is scored, on one test pair (a hand on the edge of a desk, then sitting on it).
  Each panel shows the frame marked by the black line on the bar below it; the bar spans the frames of the contact (green: touching the target region, red: not), and the border of the panel has the color of the shown frame.
  The badge gives the coverage over the whole bar, with a check when the contact is held.}
  \label{fig:supp_metric}
\end{figure*}

\paragraph{Touching and held.}
At a frame, a row touches when a sphere of its body part lies within $[-3, 5]$\,mm of the object on the row's target surface.
A row's coverage is its share of touching frames among the contact's frames after the ramp-in.
A sitting contact is held when an active pelvis row covers at least 0.8, a pushing or pulling contact when every row is active and covers at least 0.8, and a leaning, resting or stepping contact when an active row covers at least 0.7.
\cref{fig:supp_metric} illustrates the rule on one test pair.

\paragraph{Achieved.}
A held contact achieves its function when the following holds on at least 80\% of its frames.
Sitting: a 5\,cm vertical probe below the pelvis reaches within 2\,cm of the target, and the center of mass lies at most 4\,cm outside the convex hull of the spheres within 2\,cm of the object or the floor.
Leaning: the angle between the torso axis and the plane of the supporting surface exceeds the person's by at most $15^\circ$; for an object that is carried, achieved equals held.
Resting and bracing: the elevation of the upper arm exceeds the person's by at most $35^\circ$; for a forearm contact, wherever the person's elbow and wrist both lie within 6\,cm of the object, both ends of the robot's forearm lie within 2\,cm of the target.
Pushing and pulling: the upper arm is raised at most $35^\circ$ above the person's, measured in the world or relative to the trunk; the pelvis is at most 15\,cm below the reference outside seated frames; the palm faces the object; and on frames where both objects move faster than 0.1\,m/s, the hand stays on the person's side of the object along the motion.
Stepping: achieved equals held.
The arm of a pushing or pulling contact is also measured relative to the trunk because a trunk bent forward to reach a low handle raises the arm against the vertical.

\paragraph{Substitution, release and spurious contacts.}
Achieved with substitution also accepts a resting contact that is not achieved as the person's when, on at least 80\% of its frames, the arm is relaxed by the criterion above and supported, with a hand within 2\,cm of the robot's own hip or knee or a part of the arm within 2\,cm of the object.
Release accuracy considers the contacts that our method releases because the target lacks their part or they are out of reach; a release counts as accurate unless, on more than a third of the contact's frames, the body part is within 5\,cm of the person's original contact points and more than 3\,cm from every surface of the target.
A spurious contact is a body group that stays within 1\,cm of a part of the target for at least ten consecutive frames, where no contact is bound to that part and the person never touched the corresponding part of the source object; we report the mean count per pair and the share of pairs without one.

\paragraph{Looser criterion.}
A contact is near when its body chain has a surface point within 3\,cm of the target object, with no point deeper than 3\,cm inside, in at least 70\% of its frames.
It is measured on the surface of the robot's meshes over all frames of the contact, whereas held uses the contact spheres after the ramp-in, so the two are not nested.

\paragraph{Physical metrics.}
Object penetration is the deepest of about 3000 samples per square meter of the robot's visual meshes inside a closed part of the target, reported as maximum, 95th percentile and share of frames deeper than 1\,cm.
Floor penetration uses the lowest vertex of the robot's meshes.
Foot skating is the mean horizontal ankle speed on frames where the robot's foot is below 2\,cm and the person's same foot is planted, measured at the same point for the person, together with the share of such frames above 0.1\,m/s.
The person's feet move at \PlSkatePerson\,mm/s on these frames, and foot speed and sliding are averaged over the pairs with planted frames.
A frame is unsupported when no foot is near the floor and no support contact is near the object while the person is not airborne.
Self-collision counts frames with a self-penetration above 1\,cm, and smoothness is the 95th percentile of joint accelerations and jerks.
The trunk deviation is the mean difference in pitch and roll between the robot's trunk and the person's.
All methods are measured on the \nOmniOut{} test pairs for which every method returns a motion and averaged over these pairs (\cref{tab:main}).

\section{Human annotation}
\label{sec:supp_anno}
\paragraph{Protocol.}
Each annotated relation is one contact measured on the person in a source demonstration: a body group, an object region and a time span, shown with the body and the object parts colored.
For every relation, an annotator chooses its function (support, brace, rest, manipulate, incidental or unclear) and whether the interaction needs it.
The \nRelations{} relations cover the sources of \nScoredPairs{} of the \nTestPairs{} test pairs.
Four annotators labeled all relations independently.
The annotators label only the person's contacts and never see the output of any method.

\paragraph{Scoring rule.}
The rule was fixed before any agreement or score was computed.
A label counts when at least three of the four annotators choose it, and a relation is scored when both its function and its necessity have such a label; split votes are left out.
Scored relations are those labeled necessary with the function support, brace, rest or manipulate, and held and achieved are computed on them with the annotators' function labels, by the same code as the main table.
As sensitivity analyses we also use the plurality label and each annotator alone.

\paragraph{Agreement and results.}
Of the \nRelations{} relations, 404 have a consensus label and \nScored{} are scored.
A relation counts once in every test pair of its source, which gives \nScoredInst{} scored relation--pair instances over \nScoredPairs{} test pairs.
Fleiss' $\kappa$ is \KappaFunc{} for function and \KappaNec{} for necessity, and pairwise agreement ranges from 81.1\% to 91.0\% for function and from 90.1\% to 92.3\% for necessity.
With the plurality labels or with any single annotator's labels, our results change by at most one point.

\paragraph{Agreement of the contact program with human judgment.}
In a second study, 12 annotators each labeled 120 relations, drawn at random from the relations above with a seed fixed in advance.
We compare the function and the necessity that the contact program assigns, reading task-defining as necessary, with the plurality label of eleven annotators, leaving out each annotator in turn; ties are left out (\cref{tab:supp_agree}).
The program agrees with the annotators on 80\% of the functions and 96\% of the necessity labels, more often than the left-out annotator does (72\% and 76\%).

\begin{table}[h]
  \centering
  \footnotesize
  \begin{tabular}{@{}lcc@{}}
    \toprule
    & Function & Necessity \\
    \midrule
    Contact program & \textbf{80.0} & \textbf{96.2} \\
    Left-out annotator & 72.3 & 76.1 \\
    \bottomrule
  \end{tabular}
  \caption{Agreement (\%) with the plurality label of the other annotators on 120 relations, averaged over the left-out annotator.}
  \label{tab:supp_agree}
\end{table}

\section{Method details}
\label{sec:supp_method}
\paragraph{Parameters.}
The method has the 25 parameters of \cref{tab:supp_params}.
Most other constants are fixed multiples or functions of them (\eg the contact distance $2.5\epsilon$ and the level weights $10^3$, $10$ and $1$ times $W$), physical-model numbers (\eg the friction coefficient $0.7$) or implementation settings such as an iteration limit.

\begin{table}[h]
  \centering
  \footnotesize
  \setlength{\tabcolsep}{3pt}
  \begin{tabular}{@{}llp{0.62\linewidth}@{}}
    \toprule
    Parameter & Value & Role \\
    \midrule
    $\epsilon$ & 1\,cm & contact-scale tolerance; contact tests and clearances are multiples of it \\
    $W$ & $10^5$ & weight of a supporting contact residual (per m$^2$); anchor of the level weights \\
    $W_\mathrm{track}$ & 10 & weight of unit-order tracking terms (interaction mesh, reference, directions) \\
    $T_\mathrm{ramp}$ & 0.27\,s & contact, balance and free-arm ramps \\
    $T_\mathrm{smooth}$ & 0.17\,s & smoothing windows, minimum still durations \\
    $T_\mathrm{phase}$ & 0.3\,s & minimum phase; segment minimum $T_\mathrm{phase}/3$, gap merge $T_\mathrm{phase}/2$ \\
    $T_\mathrm{long}$ & 1.0\,s & movement time scale (foot swing,\newline placement smoothing) \\
    $s_\mathrm{held}$ & 0.8 & share of its frames on which a contact holds \\
    $s_\mathrm{cell}$ & 0.7 & share of a row on its cell; its complement is the part and seat-load share \\
    $s_\mathrm{maj}$ & 0.5 & majority share \\
    $c_\mathrm{up}$ & 0.7 & cosine of ``faces up'' \\
    $\theta_\mathrm{face}$ & $60^\circ$ & loose facing angle (palm side, support up, surface agreement) \\
    $\theta_\mathrm{trunk}$ & $12^\circ$ & trunk budget: posture cone, twist, back lean \\
    $\theta_\mathrm{recline}$ & $5^\circ$ & recline budget \\
    $\theta_\mathrm{arm}$ & $20^\circ$ & arm-lift budget of supporting and pushing arms \\
    $\theta_\mathrm{arm}^\mathrm{max}$ & $35^\circ$ & arm-lift acceptance: upper arm at most this far above the person's \\
    $\Delta_\mathrm{pose}$ & 0.6\,rad & pose-change budget of the reach check \\
    $v_\mathrm{still}$ & 0.05\,m/s & still versus moving speed of a point \\
    $a_\mathrm{static}$ & 1.5\,m/s$^2$ & quasi-static acceleration bound of the\newline load analysis \\
    $a_\mathrm{flight}$ & 4.0\,m/s$^2$ & flight detection tolerance (jumps, lifts) \\
    $G$ & 3 & cells per functional-surface axis \\
    $N_\mathrm{votes}$ & 3 & votes of the language and\newline vision--language models \\
    $r_\mathrm{effort}$ & 1.5 & necessity: counterfactual effort ratio \\
    $f_\mathrm{lap}$ & 0.3 & a released hand rests this far along the thigh \\
    $r_\mathrm{shin}$ & 0.6--1.05 & foot-rest distance range, in shin lengths \\
    \bottomrule
  \end{tabular}
  \caption{The 25 parameters of the method.}
  \label{tab:supp_params}
\end{table}

\paragraph{Contact program.}
Contacts are detected on 13 body chains: the pelvis and thighs, the back, the head, and the left and right upper arms, forearms, hands, shins and feet.
An item is necessary at a frame when removing it makes balance infeasible or raises the effort of the solution by more than $r_\mathrm{effort}$, and a load-bearing item that is necessary in at least $s_\mathrm{maj}$ of its frames is task-defining, whatever label the language model gives it.
The language model sees at most ten keyframes and labels each item by majority \mbox{over $N_\mathrm{votes}$ votes.}

\paragraph{Functional binding.}
PartField features are clustered into eight parts per object, and the vision--language model labels each part by majority over $N_\mathrm{votes}$ votes.
Functional surfaces are the connected regions of six orientation classes (top, bottom, front, back, left and right), and a surface offers the functions carried by at least $1-s_\mathrm{cell}$ of its samples.
Every functional surface is divided into $G\times G$ cells.

\paragraph{Optimization.}
The level weights are $10^3W$, $10W$ and $W$ for levels 0, 1 and 2, which hold physical validity, the contacts, and static balance.
Level~2 also holds the rows of a task-defining contact that lie off its main surface, and a supporting contact that is far from its surface is drawn in gently, so that it cannot drag the body away from a task-defining one.
The sequential quadratic program uses a trust region and a line search on the true objective; the per-frame subproblems are solved with Clarabel~\cite{goulart2026clarabel} and the whole-sequence subproblems with a banded interior-point method that exploits their temporal structure; a first stage solves the frames in temporal order from several initializations, and a second stage refines the whole sequence jointly.
The anchor of a row is set before solving: the person's contact vertices of the row are carried onto the robot by their normalized coordinates within corresponding body segments, and the anchor is the collision sphere of the standing robot nearest to their centroid.
At every linearization, a row is served by the sphere of its body chain that lies closest to the row's box and to the anchor, and the previous sphere is kept unless it is worse by more than $\epsilon$.
The coverage of a clause is the fraction of its frames in which its rows touch their boxes.
Inside the solver, a task-defining contact counts as held from a coverage of 0.8.
Besides the forward, backward and previous-solution initializations, extra starts are used when a task-defining contact is not held.
Candidates are ranked by the number of task-defining contacts held, then by their summed coverage in bins of $0.1$, then by the objective.
When a task-defining contact fails after a solve, contacts of lower importance yield in priority passes: feet that cannot stay on the floor under a high seat are first re-planted and then released, supporting contacts that hold the body away from a task-defining contact become bounded (linear) penalties, and supporting contacts that fail are allowed anywhere within the region of their target surface that offers their function.

\paragraph{Function-aware verification.}
Every contact is checked with the criterion of its function: a seat contact must be held and bear the body, a back contact must lean as the person does, a hand that pushes or pulls must move the object, and the upper arm of a supporting or pushing arm may rise at most $\theta_\mathrm{arm}^\mathrm{max}$ above the person's.
Each failure is attributed to reach, collision, a conflict with another contact, or posture, and the function of the contact decides which repairs are tried, mildest first: the trunk or the arm follows the person's directions more closely; a grip moves on the same surface to where the robot's shorter arm reaches it; the hips bend; a supporting contact that pulls the body away becomes a bounded penalty; and a supporting arm that cannot hold its contact is relaxed and then released.
Posture checks compare the whole body with the person's, and a failing check is repaired like any other.
A task-defining contact is never relaxed or released.
The motion is solved again with the first repair of every failing check and the previous solution as an additional start, and checks that still fail move to their next repair, for a fixed number of rounds.

\paragraph{Generative completion.}
\emph{Necessary transitions} are generated when a seat contact cannot be reached in the demonstrated way or the body would rise without support, as an ordinary mount or as a jump onto a higher seat; \emph{natural completion} regenerates the limbs whose contacts were released and changes only their joints, so every realized contact stays as solved.
A generated jump is accepted only if it pushes off from the floor without being held up or pulled by a contact and keeps the trunk, the thighs and the heading close to the person's.
The vision--language model checks every result by majority over $N_\mathrm{votes}$ votes, and after a rejection the language model rewrites the prompt for the generator.

\paragraph{Language model.}
All language and vision--language queries use the default model of the Codex CLI~\cite{openai2026codexcli} 0.160.0, GPT-6.1 Sol~\cite{openai2026gpt61sol}, with low reasoning effort.
On 29 random training pairs, replacing it with GPT-6 Astra~\cite{openai2026gpt6astra} at medium reasoning effort changes 3\% of the labels, and the rates of held and achieved contacts stay between those of two runs of the default model.

\section{Baselines}
\label{sec:supp_baselines}
All baselines run from their official repositories without changes to their algorithms: GMR~\cite{araujo2025gmr} (commit bb1bbe4, MIT license), OmniRetarget~\cite{yang2025omniretarget} as released in holosoma (commit b633c2f, Apache-2.0) and HOI-Retarget~\cite{shin2026hoiretarget} (commit b341dad, BSD-3).
Every method receives the same person motion, scaled to the robot exactly as for our method, the same target object and object motion, the ground at $z=0$, and 30 frames per second.
\begin{itemize}
\item \textbf{GMR} solves per-frame differential inverse kinematics on the person's joints and does not see the object. Because its input is already scaled to the robot, we neutralize its own height scaling, and we solve the first frame to convergence.
\item \textbf{OmniRetarget} preserves an interaction mesh under hard constraints with sequential convex programming, with the object decomposed into convex parts. It requires MuJoCo~\cite{todorov2012mujoco} 3.10.0; with later versions its Jacobians vanish and it fails silently. Its G1 model differs from ours in the position of the waist joint axes, which moves points on the upper body by at most 6\,mm; scoring its motions with its own waist geometry changes none of the held \mbox{or achieved contacts.}
\item \textbf{HOI-Retarget} combines kinematic inverse kinematics with windowed nonlinear optimization over palm and foot contacts; it receives the target object and its trajectory directly, with its own object scaling switched off.
\end{itemize}
HOI-Retarget and OmniRetarget take contact points on the target object.
We transfer them from the person's contacts with a generic rule that does not use our method: through the same face and barycentric coordinates when the target keeps the mesh topology of the source (E1, E4), and to the nearest target surface point after placement otherwise (E2, E3, E5).
All outputs are scored with the same code on the same contacts and frames; a pair without output counts as not held, and \cref{sec:supp_results} reports the subset of pairs on which every method returns a motion.

\section{Additional results}
\label{sec:supp_results}
\paragraph{Per dataset and per contact type.}
\Cref{tab:supp_datasets} lists the main metrics per dataset: our method leads on every dataset.
Its mean over the kinds of contact (Mean) and its 3\,cm and human-label columns are those of \cref{tab:main}.
\Cref{tab:supp_types} splits them by contact type, and our method leads for every type.
\begin{table*}[t]
  \centering
  \small
  \newcommand{\ha}[2]{#1\,/\,#2}
  \setlength{\tabcolsep}{4pt}
  \begin{tabular}{@{}lccccccc|c|c|c@{}}
    \toprule
    Method & BEHAVE & OMOMO & HODome & HUMOTO & IMHD & ParaHome & TRUMANS & Mean & 3\,cm & Human labels \\
    \midrule
    GMR~\cite{araujo2025gmr} & \ha{\TabGmrBehaveH}{\TabGmrBehaveA} & \ha{\TabGmrOmomoH}{\TabGmrOmomoA} & \ha{\TabGmrHodomeH}{\TabGmrHodomeA} & \ha{\TabGmrHumotoH}{\TabGmrHumotoA} & \ha{\TabGmrImhdH}{\TabGmrImhdA} & \ha{\TabGmrParahomeH}{\TabGmrParahomeA} & \ha{\TabGmrTrumansH}{\TabGmrTrumansA} & \ha{\GmrHeld}{\GmrAch} & \GmrLoose & \ha{\HumGmrHeld}{\HumGmrAch} \\
    HOI-Retarget~\cite{shin2026hoiretarget} & \ha{\TabHoiBehaveH}{\TabHoiBehaveA} & \ha{\TabHoiOmomoH}{\TabHoiOmomoA} & \ha{\TabHoiHodomeH}{\TabHoiHodomeA} & \ha{\TabHoiHumotoH}{\TabHoiHumotoA} & \ha{\TabHoiImhdH}{\TabHoiImhdA} & \ha{\TabHoiParahomeH}{\TabHoiParahomeA} & \ha{\TabHoiTrumansH}{\TabHoiTrumansA} & \ha{\HoiHeld}{\HoiAch} & \HoiLoose & \ha{\HumHoiHeld}{\HumHoiAch} \\
    OmniRetarget~\cite{yang2025omniretarget} & \ha{\TabOmniBehaveH}{\TabOmniBehaveA} & \ha{\TabOmniOmomoH}{\TabOmniOmomoA} & \ha{\TabOmniHodomeH}{\TabOmniHodomeA} & \ha{\TabOmniHumotoH}{\TabOmniHumotoA} & \ha{\TabOmniImhdH}{\TabOmniImhdA} & \ha{\TabOmniParahomeH}{\TabOmniParahomeA} & \ha{\TabOmniTrumansH}{\TabOmniTrumansA} & \ha{\OmniHeld}{\OmniAch} & \OmniLoose & \ha{\HumOmniHeld}{\HumOmniAch} \\
    Ours & \ha{\TabOursBehaveH}{\TabOursBehaveA} & \ha{\TabOursOmomoH}{\TabOursOmomoA} & \ha{\TabOursHodomeH}{\TabOursHodomeA} & \ha{\TabOursHumotoH}{\TabOursHumotoA} & \ha{\TabOursImhdH}{\TabOursImhdA} & \ha{\TabOursParahomeH}{\TabOursParahomeA} & \ha{\TabOursTrumansH}{\TabOursTrumansA} & \ha{\textbf{\OursHeld}}{\textbf{\OursAch}} & \textbf{\OursLoose} & \ha{\textbf{\HumOursHeld}}{\textbf{\HumOursAch}} \\
    \bottomrule
  \end{tabular}
  \caption{Contacts held / functions achieved (\%) on the \nTestPairs{} test pairs, per dataset.}
  \label{tab:supp_datasets}
\end{table*}

\begin{table*}[t]
  \centering
  \small
  \begin{tabular}{@{}lcccccc@{}}
    \toprule
    Method & Sit & Lean & Rest & Push/pull & Lie & Step \\
    \midrule
    GMR & \TypeRowGmr \\
    HOI-Retarget & \TypeRowHoi \\
    OmniRetarget & \TypeRowOmni \\
    Ours & \TypeRowOurs \\
    \bottomrule
  \end{tabular}
  \caption{Contacts held / functions achieved (\%) by kind of contact on the \nTestPairs{} test pairs.}
  \label{tab:supp_types}
\end{table*}

\paragraph{Common subset.}
On the \nOmniOut{} test pairs for which every method returns a motion, our method holds \CommonOursHeld\% of the contacts and achieves \CommonOursAch\%, against \CommonGmrHeld\,/\,\CommonGmrAch\% for GMR, \CommonHoiHeld\,/\,\CommonHoiAch\% for HOI-Retarget and \CommonOmniHeld\,/\,\CommonOmniAch\% for OmniRetarget; within 3\,cm, the rates are \CommonOursLoose\%, \CommonGmrLoose\%, \CommonHoiLoose\% and \CommonOmniLoose\%.

\paragraph{Unchanged objects.}
\Cref{tab:supp_sets} reports the main metrics on the \nEZeroPairs{} test demonstrations paired with their own, unedited objects; OmniRetarget returns no motion for \nEZeroOmniFail{} of them.
The baselines bring the body within 3\,cm of the object for \EZeroOmniLoose--\EZeroHoiLoose\% of the contacts but hold at most \EZeroBaseHeldMax\%, while \mbox{our method holds \EZeroOursHeld\%.}
\begin{table}[t]
  \centering
  \small
  \newcommand{\ha}[2]{#1\,/\,#2}
  \begin{tabular}{@{}lcc@{}}
    \toprule
    Method & Held / ach. & 3\,cm \\
    \midrule
    GMR & \ha{\EZeroGmrHeld}{\EZeroGmrAch} & \EZeroGmrLoose \\
    HOI-Retarget & \ha{\EZeroHoiHeld}{\EZeroHoiAch} & \EZeroHoiLoose \\
    OmniRetarget & \ha{\EZeroOmniHeld}{\EZeroOmniAch} & \EZeroOmniLoose \\
    Ours & \textbf{\ha{\EZeroOursHeld}{\EZeroOursAch}} & \textbf{\EZeroOursLoose} \\
    \bottomrule
  \end{tabular}
  \caption{Unchanged objects (E0), \nEZeroPairs{} test pairs: contacts held / functions achieved and contacts within 3\,cm (\%).}
  \label{tab:supp_sets}
\end{table}
\paragraph{InterAct.}
We also test on InterAct~\cite{xu2025interact}, which was not used during development.
Its other sequences come from datasets of our benchmark, so the test uses its CHAIRS sequences~\cite{jiang2023chairs}, whose chairs are all new to our method.
Sources were selected by a rule fixed before any sequence was looked at: \nIntSources{} sources on \nIntChairs{} chairs, edited as in the main benchmark, give \nIntBuilt{} pairs, and the rule of the main benchmark for replaced objects that overlap the person removes 3 of them.
All methods run unchanged on the remaining \nIntPairs{} pairs; OmniRetarget returns no motion for \nIntOmniFail{} of them, which count as not held.
Our method holds \IntOursHeld\% of the contacts and achieves \IntOursAch\%, against at most \IntBaseHeldMax\% held by the baselines, and it leads for every kind of edit (\cref{tab:supp_interact}; means over the four kinds of contact that occur).
\begin{table*}[t]
  \centering
  \small
  \begin{tabular}{@{}lccccccc@{}}
    \toprule
    & Scaled & Part removed & Part added & Height changed & Replaced & \multicolumn{2}{c}{All} \\
    & (20) & (4) & (11) & (15) & (6) & \multicolumn{2}{c}{(\nIntPairs)} \\
    \cmidrule(lr){2-6}\cmidrule(l){7-8}
    Method & Held / ach. & Held / ach. & Held / ach. & Held / ach. & Held / ach. & Held / ach. & 3\,cm \\
    \midrule
    GMR & \IntRowGmr & \IntGmrHeld\,/\,\IntGmrAch & \IntGmrLoose \\
    HOI-Retarget & \IntRowHoi & \IntHoiHeld\,/\,\IntHoiAch & \IntHoiLoose \\
    OmniRetarget & \IntRowOmni & \IntOmniHeld\,/\,\IntOmniAch & \IntOmniLoose \\
    Ours & \IntRowOurs & \textbf{\IntOursHeld\,/\,\IntOursAch} & \textbf{\IntOursLoose} \\
    \bottomrule
  \end{tabular}
  \caption{InterAct (CHAIRS sequences): contacts held / functions achieved and contacts within 3\,cm (\%), by kind of edit, with the number \mbox{of pairs in parentheses.}}
  \label{tab:supp_interact}
\end{table*}

\begin{figure*}[t]
  \centering
  \includegraphics[width=0.9\linewidth]{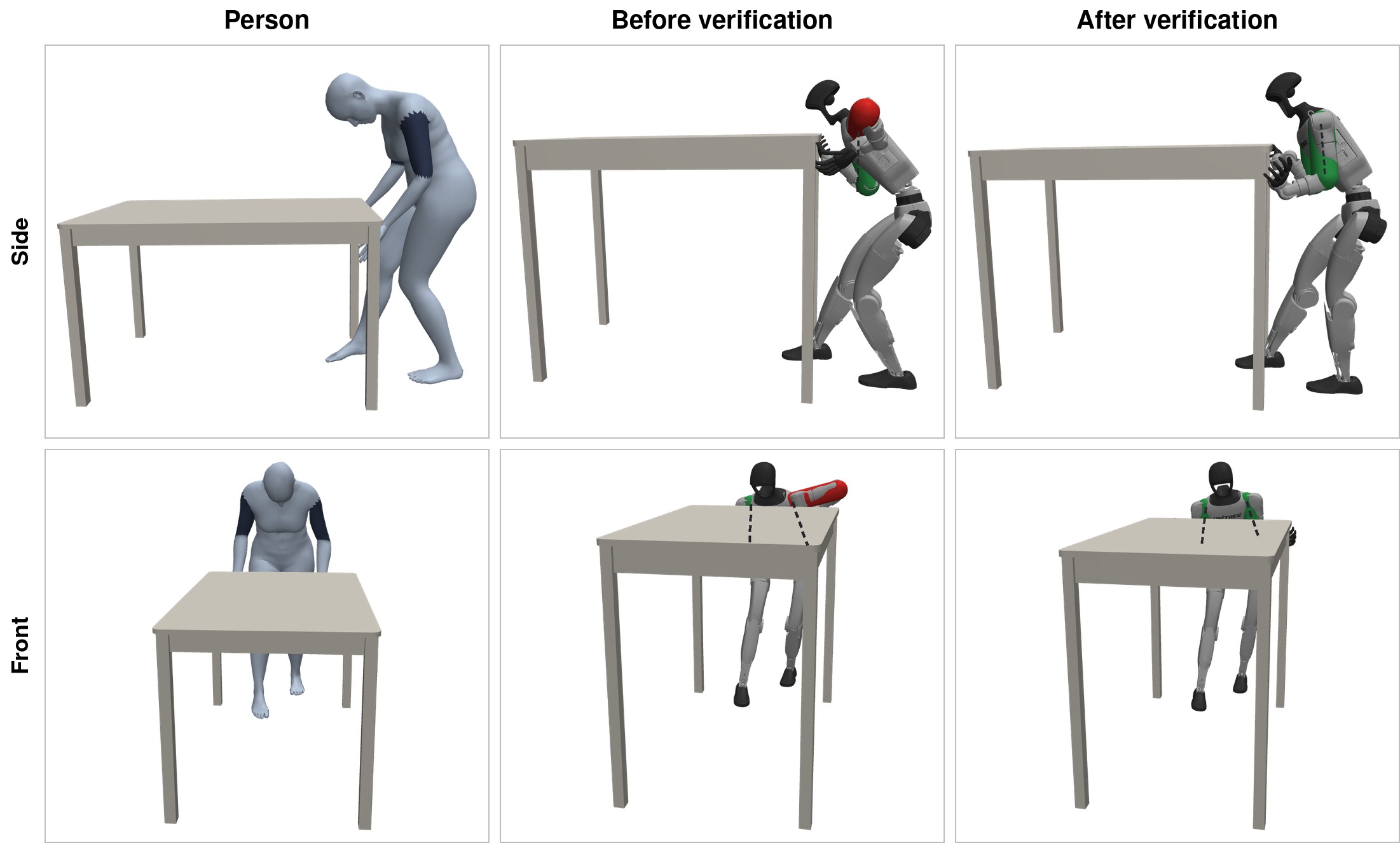}
  \caption{Function-aware verification on a HUMOTO training pair in which the table is raised to 1.4 times its height, at the same frame before and after verification.}
  \label{fig:supp_feedback}
\end{figure*}

\paragraph{Semantic layer.}
\Cref{tab:supp_ablation} breaks the ablations of the semantic layer down by function; All is the mean over the six kinds of contact.
Each variant switches off one component and, like the full method in this table, runs the retargeting stage without completion.
All rows of the table share the contacts and importance labels of the full method.
Without function-aware verification, no contact or arm is checked or solved again after the optimization.
This variant is rerun on the \nAblOuterPairs{} test pairs on which feedback is triggered, and the other pairs keep the motion of the full method.
\Cref{fig:supp_feedback} shows a training pair on which verification lowers an arm.
\begin{table*}[t]
  \centering
  \small
  \begin{tabular}{@{}lcccccccc@{}}
    \toprule
    Variant & Lost\,/\,gained & All & Sit & Lean & Rest & Push/pull & Lie & Step \\
    \midrule
    Full method, retargeting stage & -- & \AblRowFull \\
    Other random seed & \AblSeedLost\,/\,\AblSeedGain & \AblRowSeed \\
    \midrule
    w/o functional labels & \AblNoFOneLost\,/\,\AblNoFOneGain & \AblRowNoFOne \\
    w/o semantic layer & \AblGeomLost\,/\,\AblGeomGain & \AblRowGeom \\
    w/o part-function gate & \AblNoFTwoLost\,/\,\AblNoFTwoGain & \AblRowNoFTwo \\
    w/o function-aware verification$^\dagger$ & \AblNoFbkLost\,/\,\AblNoFbkGain & \AblRowNoFbk \\
    \bottomrule
  \end{tabular}
  \caption{Ablations of the semantic layer on the \nAblPairs{} test pairs: contacts lost / gained relative to the full method, and contacts held / functions achieved per kind of contact (\%).
  $^\dagger$Rerun on the \nAblOuterPairs{} pairs on which function-aware verification is triggered.}
  \label{tab:supp_ablation}
\end{table*}

\paragraph{Contact-first selection and sphere selection.}
\Cref{tab:supp_rank} compares the full method with two variants of its solver.
The first ranks the candidates by their objective value.
It also drops the extra starts, and inside the solver it treats a task-defining contact as held from a coverage of 0.7 instead of 0.8.
The second lets each row be served only by its anchor, so that its sphere is fixed before solving and kept in every solve, including those of function-aware verification and completion.
REACT~\cite{shibata2026react} likewise fixes the robot point of each contact through a precomputed correspondence between the human and the robot surface, obtained there by non-rigid registration.
All three run the full pipeline, including function-aware verification and completion, on two sets of training pairs: \nAblFlipPairs{} pairs flagged as seed-sensitive during development, with seeds 1 to 3, and \nAblSubPairs{} pairs drawn from all datasets, with seed 1.
They are scored alike with the solver's coverage.
A clause or row flips when its status differs between the seeds.
The coverage range is the difference between the highest and the lowest coverage of a task-defining clause over the seeds, and lost and gained are relative to the full method on the same pairs.
Contact-first selection holds more task-defining contacts on both sets than ranking by objective value, and its task-defining contacts flip on fewer pairs.
With the spheres fixed to their anchors, the method holds fewer task-defining contacts on both sets, task-defining contacts flip on \AblFlipVFivePairs{} pairs, and \AblFlipVFiveRows{} supporting rows change with the seed; the solver uses \AblVFiveExtraSweeps\% more sweeps.
\begin{table*}[t]
  \centering
  \small
  \setlength{\tabcolsep}{6pt}
  \begin{tabular}{@{}lccc@{}}
    \toprule
    & Full method & Ranked by objective & Sphere fixed before solving \\
    \midrule
    \multicolumn{4}{@{}l}{\emph{\nAblFlipPairs{} seed-sensitive pairs, seeds 1--3}} \\
    Task-defining held, per seed (of \nAblFlipTask) & \AblFlipRefSeeds & \AblFlipVZeroSeeds & \AblFlipVFiveSeeds \\
    Pairs\,/\,clauses with a task flip & \AblFlipRefPairs\,/\,\AblFlipRefClauses & \AblFlipVZeroPairs\,/\,\AblFlipVZeroClauses & \AblFlipVFivePairs\,/\,\AblFlipVFiveClauses \\
    \quad at a coverage of 0.7 & \AblFlipRefPairsSeven\,/\,\AblFlipRefClausesSeven & \AblFlipVZeroPairsSeven\,/\,\AblFlipVZeroClausesSeven & \AblFlipVFivePairsSeven\,/\,\AblFlipVFiveClausesSeven \\
    Mean task coverage range & \AblFlipRefRange & \AblFlipVZeroRange & \AblFlipVFiveRange \\
    Supporting rows held, per seed & \AblFlipRefRowSeeds & \AblFlipVZeroRowSeeds & \AblFlipVFiveRowSeeds \\
    Supporting rows that flip & \AblFlipRefRows & \AblFlipVZeroRows & \AblFlipVFiveRows \\
    \midrule
    \multicolumn{4}{@{}l}{\emph{\nAblSubPairs{} sampled pairs, seed 1}} \\
    Task-defining held & \AblSubRefTask & \AblSubVZeroTask & \AblSubVFiveTask \\
    Task-defining lost\,/\,gained & -- & \AblVZeroLost\,/\,\AblVZeroGain & \AblVFiveLost\,/\,\AblVFiveGain \\
    Supporting rows lost\,/\,gained & -- & \AblSubVZeroRowLost\,/\,\AblSubVZeroRowGain & \AblSubVFiveRowLost\,/\,\AblSubVFiveRowGain \\
    \midrule
    Solver sweeps (relative) & 1 & \AblVZeroSweeps & \AblVFiveSweeps \\
    \bottomrule
  \end{tabular}
  \caption{Ablations of the solver on training pairs: ranking the candidates by their objective value, and fixing the sphere of \mbox{each contact before solving.}}
  \label{tab:supp_rank}
\end{table*}

\paragraph{Parameter sensitivity.}
We scale each of the \nSensParams{} parameters of \cref{tab:supp_params} that act on retargeting by 0.75 and by 1.25 and rerun the retargeting stage on \nSensPairs{} training pairs, four for each contact type, drawn at random among the training pairs that contain it.
The vote count acts only on the language and vision--language models and keeps its value; $s_\mathrm{held}$ is raised to 0.9, since at 1 a contact would have to hold on every frame, $G$ takes 2 and 4, and both ends of $r_\mathrm{shin}$ are scaled.
All runs use seed~1, the cached language-model labels, and neither function-aware verification nor completion; seeds 2 and 3 at the default values give the change that the seed alone causes.
\Cref{tab:supp_sens} lists all results as changes relative to the default values with seed 1.
Pairs counts the pairs whose motion differs from the default.
For the task-defining contacts, it gives those lost and gained, of the \nSensTaskHeld{} held among \nSensTask, and the change in their mean coverage, scored as in \cref{tab:supp_rank}.
For the scored contacts, it gives the change in the number held and achieved among the \nSensScored{} contacts scored as in \cref{sec:supp_metrics} (\nSensHeld{} and \nSensAch{} at the default values).
The physical columns give the change in the per-pair mean of the deepest object penetration, the foot skating speed and the 95th percentile of the joint jerk (\SensPenBase\,mm, \SensSkateBase\,mm/s and \SensJerkBase\,rad/s$^3$ at the default values).
Two parameters, $\Delta_\mathrm{pose}$ and $a_\mathrm{flight}$, leave every motion unchanged.
For \nSensParamsSmall{} of the \nSensParams{} parameters, neither setting loses more than two of the \nSensTaskHeld{} task-defining contacts held at the default values, and for \nSensParamsNone{} neither loses any; another seed loses one.
The mean deepest penetration into the object rises by at most \SensPenRiseMax\,mm in any setting.
\begin{table}[t]
  \centering
  \small
  \setlength{\tabcolsep}{4pt}
  \begin{tabular}{@{}lcccccc@{}}
    \toprule
    Method & Sit & Lean & Rest & Push/pull & Lie & Step \\
     & (\PhysNSit) & (\PhysNLean) & (\PhysNRest) & (\PhysNDrive) & (\PhysNLie) & (\PhysNStep) \\
    \midrule
    GMR & \PhysGmrSit & \PhysGmrLean & \PhysGmrRest & \PhysGmrDrive & \PhysGmrLie & \textbf{\PhysGmrStep} \\
    HOI-Retarget & \PhysHoiSit & \PhysHoiLean & \PhysHoiRest & \textbf{\PhysHoiDrive} & \PhysHoiLie & \PhysHoiStep \\
    OmniRetarget & \PhysOmniSit & \PhysOmniLean & \PhysOmniRest & \PhysOmniDrive & \PhysOmniLie & \PhysOmniStep \\
    Ours & \textbf{\PhysOursSit} & \textbf{\PhysOursLean} & \textbf{\PhysOursRest} & \PhysOursDrive & \textbf{\PhysOursLie} & \PhysOursStep \\
    \bottomrule
  \end{tabular}
  \caption{Task contacts that hold in simulation, by contact type (\%), with the number of contacts in parentheses.}
  \label{tab:supp_physics_types}
\end{table}
\begin{table*}[t]
  \centering
  \footnotesize
  \setlength{\tabcolsep}{5pt}
  \begin{tabular}{@{}llcccccccc@{}}
    \toprule
    & & & \multicolumn{2}{c}{Task-defining} & \multicolumn{2}{c}{Scored contacts} & \multicolumn{3}{c}{Physical} \\
    \cmidrule(lr){4-5}\cmidrule(lr){6-7}\cmidrule(l){8-10}
    Parameter & Value & Pairs & Lost\,/\,gained & $\Delta$coverage & $\Delta$held & $\Delta$achieved & $\Delta$pen.\ (mm) & $\Delta$skating (mm/s) & $\Delta$jerk (rad/s$^3$) \\
    \midrule
    Seed 2 & -- & 16 & 1\,/\,0 & $-$0.013 & $-$2 & $+$2 & $-$0.57 & $+$0.9 & $-$1.9 \\
    Seed 3 & -- & 16 & 0\,/\,1 & $+$0.006 & $-$4 & $-$4 & $-$1.41 & $-$1.6 & $-$1.2 \\
    \midrule
    $\epsilon$ & 0.75\,cm & 20 & 6\,/\,1 & $-$0.122 & $-$10 & $-$14 & $-$1.76 & $-$0.1 & $+$3.4 \\
    & 1.25\,cm & 20 & 0\,/\,4 & $+$0.034 & $-$4 & $+$1 & $-$1.67 & $-$6.9 & $-$0.7 \\
    $W$ & $7.5\cdot 10^{4}$ & 20 & 0\,/\,2 & $-$0.014 & $-$2 & $-$3 & $-$1.41 & $-$1.3 & $-$5.1 \\
    & $1.25\cdot 10^{5}$ & 20 & 1\,/\,0 & $-$0.013 & $-$2 & $-$4 & $-$0.86 & $+$20.2 & $-$4.1 \\
    $W_\mathrm{track}$ & 7.5 & 20 & 0\,/\,0 & $-$0.008 & $-$7 & $-$3 & $-$1.51 & $-$3.9 & $-$5.2 \\
    & 12.5 & 20 & 0\,/\,1 & $+$0.003 & $-$1 & $-$2 & $-$1.91 & $+$0.2 & $-$5.9 \\
    $T_\mathrm{ramp}$ & 0.2025\,s & 20 & 0\,/\,1 & $-$0.007 & $-$2 & $-$5 & $-$1.47 & $+$1.9 & $-$4.1 \\
    & 0.3375\,s & 20 & 1\,/\,1 & $-$0.031 & $-$10 & $-$11 & $-$1.57 & $+$1.7 & $-$4.1 \\
    $T_\mathrm{smooth}$ & 0.1275\,s & 20 & 0\,/\,2 & $+$0.004 & $-$2 & $-$1 & $-$1.78 & $+$3.7 & $+$0.3 \\
    & 0.2125\,s & 20 & 0\,/\,1 & $+$0.008 & $-$3 & $-$1 & $-$2.17 & $-$3.5 & $-$7.7 \\
    $T_\mathrm{phase}$ & 0.225\,s & 19 & 0\,/\,1 & $-$0.006 & $-$2 & 0 & $-$0.57 & $+$2.8 & $-$2.5 \\
    & 0.375\,s & 20 & 0\,/\,2 & $+$0.006 & 0 & $+$1 & $-$0.94 & $-$0.5 & $-$5.8 \\
    $T_\mathrm{long}$ & 0.75\,s & 20 & 0\,/\,1 & $+$0.002 & $-$3 & $-$9 & $-$1.33 & $+$2.9 & $-$3.4 \\
    & 1.25\,s & 19 & 0\,/\,0 & $-$0.002 & $-$1 & $-$6 & $-$0.79 & $-$1.8 & $-$8.4 \\
    $s_\mathrm{held}$ & 0.6 & 20 & 3\,/\,1 & $-$0.057 & $-$7 & $-$8 & $-$2.95 & $-$2.8 & $-$13.7 \\
    & 0.9 & 20 & 0\,/\,2 & $-$0.006 & $-$2 & $-$11 & $-$1.63 & $-$3.3 & $-$6.9 \\
    $s_\mathrm{cell}$ & 0.525 & 12 & 0\,/\,1 & $-$0.003 & $-$3 & $-$2 & $-$0.81 & $+$0.2 & $-$1.1 \\
    & 0.875 & 10 & 2\,/\,1 & $+$0.002 & $-$7 & $-$11 & $-$1.28 & $-$3.0 & $-$4.1 \\
    $s_\mathrm{maj}$ & 0.375 & 20 & 0\,/\,2 & $+$0.006 & $-$1 & $-$1 & $-$1.34 & $-$0.6 & $-$5.6 \\
    & 0.625 & 20 & 0\,/\,0 & $+$0.006 & $-$2 & $-$6 & $-$1.95 & $-$3.5 & $-$1.8 \\
    $c_\mathrm{up}$ & 0.525 & 6 & 0\,/\,1 & $-$0.002 & $-$1 & $-$4 & $-$0.75 & $+$0.2 & $-$1.6 \\
    & 0.875 & 6 & 0\,/\,0 & $+$0.001 & $-$2 & $-$1 & $-$0.63 & $+$2.2 & $+$0.8 \\
    $\theta_\mathrm{face}$ & 45$^\circ$ & 20 & 1\,/\,1 & $-$0.021 & $-$4 & $-$1 & $-$0.88 & $+$0.7 & $-$1.3 \\
    & 75$^\circ$ & 20 & 0\,/\,0 & $+$0.007 & $-$5 & $-$3 & $-$0.91 & $+$4.5 & $-$4.4 \\
    $\theta_\mathrm{trunk}$ & 9$^\circ$ & 20 & 1\,/\,1 & $-$0.017 & $-$3 & $-$7 & $-$1.14 & $-$7.5 & $-$1.2 \\
    & 15$^\circ$ & 20 & 0\,/\,1 & $-$0.011 & $-$1 & $-$3 & $-$1.25 & $-$1.9 & $-$5.5 \\
    $\theta_\mathrm{recline}$ & 3.75$^\circ$ & 18 & 0\,/\,1 & $+$0.005 & 0 & $-$1 & $-$0.09 & $+$1.5 & $-$4.7 \\
    & 6.25$^\circ$ & 18 & 1\,/\,1 & $-$0.009 & $-$1 & 0 & $-$0.86 & $-$8.9 & $-$3.2 \\
    $\theta_\mathrm{arm}$ & 15$^\circ$ & 15 & 0\,/\,0 & $+$0.001 & 0 & $-$2 & $-$0.15 & $+$0.4 & $+$1.0 \\
    & 25$^\circ$ & 15 & 0\,/\,0 & $+$0.007 & 0 & $+$1 & $-$0.51 & $-$2.7 & $-$7.3 \\
    $\theta_\mathrm{arm}^\mathrm{max}$ & 26.25$^\circ$ & 6 & 0\,/\,0 & $+$0.001 & 0 & $-$2 & $+$0.08 & $-$0.7 & $-$0.2 \\
    & 43.75$^\circ$ & 8 & 0\,/\,0 & $-$0.003 & 0 & $-$9 & $+$0.22 & $-$0.2 & $-$1.1 \\
    $\Delta_\mathrm{pose}$ & 0.45\,rad & 0 & 0\,/\,0 & 0 & 0 & 0 & 0 & 0 & 0 \\
    & 0.75\,rad & 0 & 0\,/\,0 & 0 & 0 & 0 & 0 & 0 & 0 \\
    $v_\mathrm{still}$ & 0.0375\,m/s & 17 & 0\,/\,1 & $-$0.005 & $-$4 & $-$4 & $-$1.43 & $-$1.7 & $-$12.2 \\
    & 0.0625\,m/s & 18 & 2\,/\,1 & $-$0.026 & $-$2 & $-$4 & $-$0.61 & $-$0.3 & $-$1.7 \\
    $a_\mathrm{static}$ & 1.125\,m/s$^2$ & 17 & 0\,/\,5 & $-$0.001 & 0 & $-$8 & $-$0.77 & $-$7.0 & $-$2.5 \\
    & 1.875\,m/s$^2$ & 17 & 1\,/\,1 & $-$0.021 & $-$4 & $-$3 & $-$0.92 & $+$0.8 & $-$2.7 \\
    $a_\mathrm{flight}$ & 3\,m/s$^2$ & 0 & 0\,/\,0 & 0 & 0 & 0 & 0 & 0 & 0 \\
    & 5\,m/s$^2$ & 0 & 0\,/\,0 & 0 & 0 & 0 & 0 & 0 & 0 \\
    $G$ & 2 & 20 & 1\,/\,0 & $-$0.031 & $-$5 & $-$5 & $-$1.97 & $-$2.9 & 0 \\
    & 4 & 20 & 1\,/\,1 & $-$0.015 & $-$3 & $-$5 & $-$2.01 & $-$4.6 & $-$5.2 \\
    $r_\mathrm{effort}$ & 1.125 & 0 & 0\,/\,0 & 0 & 0 & 0 & 0 & 0 & 0 \\
    & 1.875 & 1 & 0\,/\,0 & 0 & 0 & 0 & $+$0.23 & $+$1.8 & $+$4.2 \\
    $f_\mathrm{lap}$ & 0.225 & 5 & 0\,/\,0 & 0 & $-$2 & $+$2 & $-$0.17 & $-$3.1 & $-$0.2 \\
    & 0.375 & 5 & 0\,/\,0 & 0 & $-$1 & $+$1 & $-$0.10 & $-$1.5 & $-$0.8 \\
    $r_\mathrm{shin}$ & 0.45--0.7875 & 1 & 0\,/\,0 & $+$0.001 & 0 & 0 & $-$0.03 & $-$0.6 & $-$3.6 \\
    & 0.75--1.3125 & 1 & 0\,/\,0 & $+$0.001 & 0 & $-$1 & $-$0.05 & $-$0.7 & $-$3.8 \\
    \bottomrule
  \end{tabular}
  \caption{Parameter sensitivity on \nSensPairs{} training pairs: each parameter scaled by 0.75 and 1.25, as changes relative to the default values.}
  \label{tab:supp_sens}
\end{table*}

\begin{figure*}[t]
  \centering
  \includegraphics[width=\linewidth]{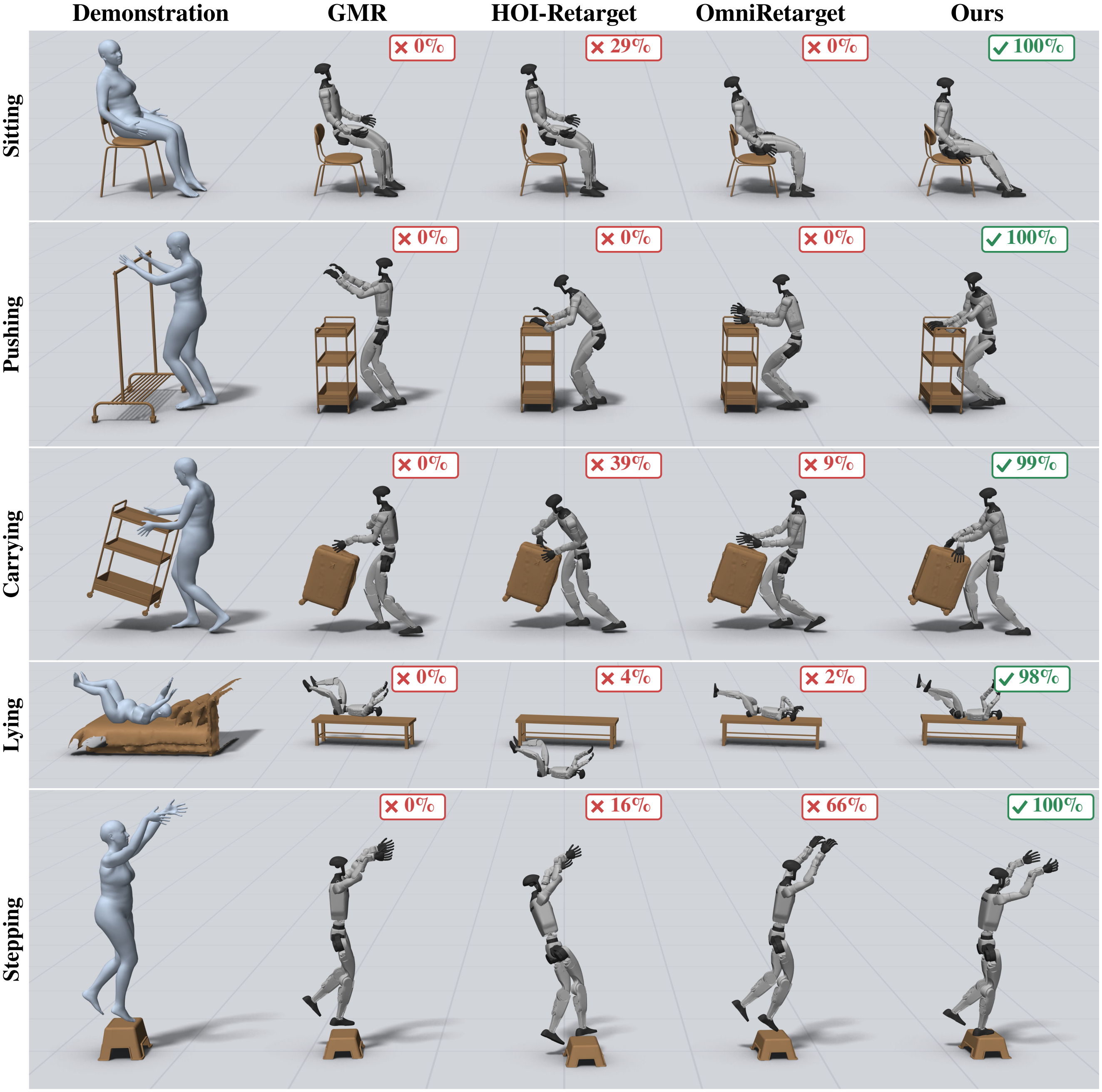}
  \caption{Examples for five kinds of contact, one test pair and one frame per row.
  As in \cref{fig:qual}, the percentage is the share of the contact's frames that touch the target region, over the whole contact rather than at the frame shown; a check marks a contact that is held \mbox{and achieves its function.}}
  \label{fig:supp_qual}
\end{figure*}

\paragraph{Qualitative examples.}
\cref{fig:supp_qual} compares the methods on examples of five kinds of contact.

\begin{figure*}[t]
  \centering
  \includegraphics[width=\linewidth]{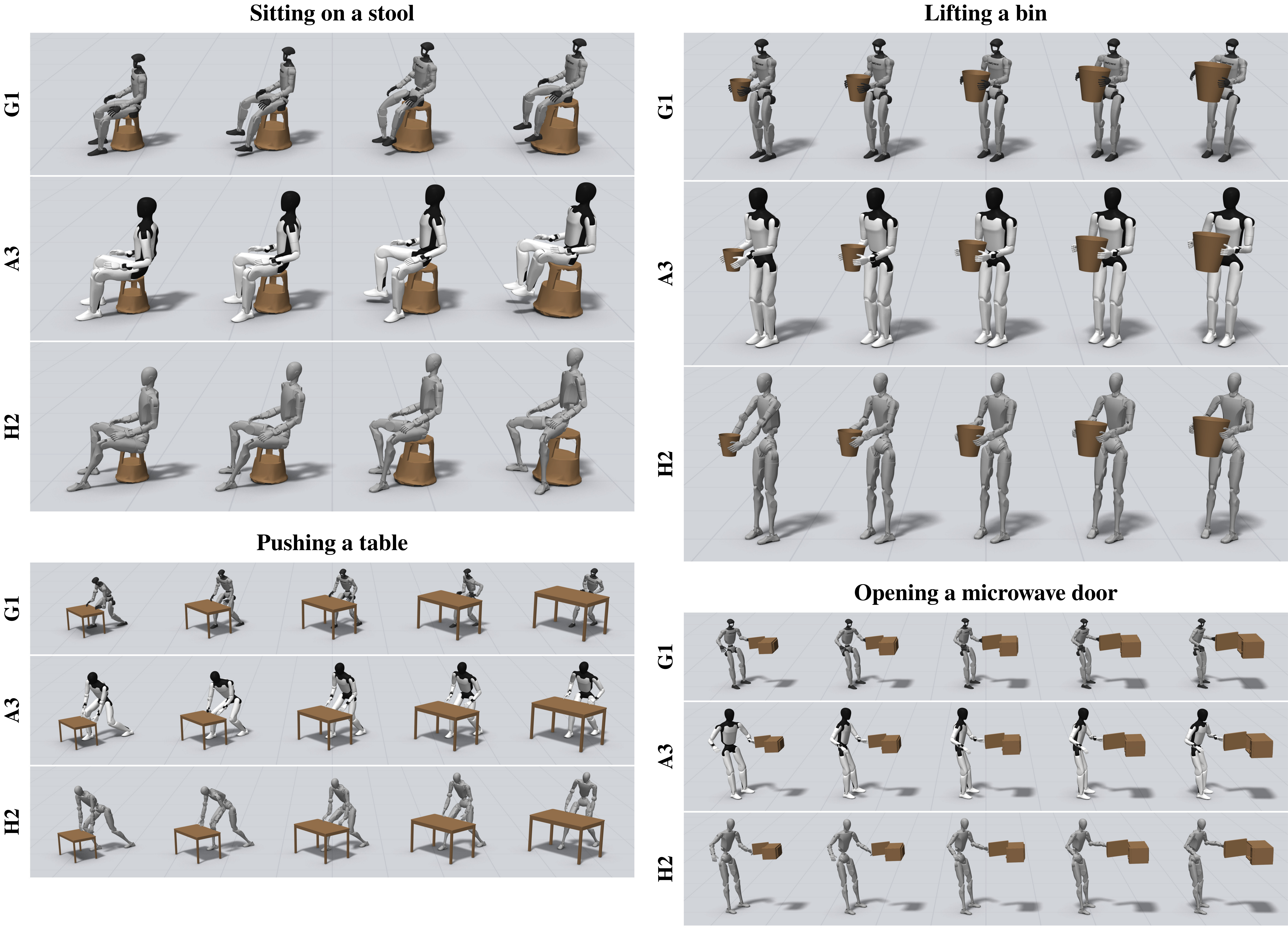}
  \caption{Objects of different sizes on three embodiments. Each block retargets one demonstration to the same object at several sizes; the objects are identical across the robots, and all robots are drawn at one scale.}
  \label{fig:supp_scale}
\end{figure*}

\paragraph{Objects of different sizes on three embodiments.}
\cref{fig:supp_scale} retargets demonstrations to the same object at several sizes on the G1, the A3 and the H2.

\section{Physics-based tracking}
\label{sec:supp_physics}
\paragraph{Setup.}
We use mjlab~\cite{zakka2026mjlab} 1.6 with MuJoCo Warp~\cite{mujocowarp_repository} and its reproduction of the BeyondMimic~\cite{liao2026beyondmimic} tracking task for the G1, keeping its observations, rewards and terminations and adding only the object and the contacts.
The object of the pair, decomposed into convex parts, follows its reference trajectory as a kinematic body, so furniture stays in place; it collides with all 33 collision bodies of the robot, which are the same as in our retargeting.
The policy observes which of the 13 body chains should touch the object at the current frame and is rewarded, with weight 1, by the fraction of these chains that press on the object with at least 1\,N.
The target chains are those of the task contacts scored in the main table (\cref{sec:supp_metrics}) and are identical for all methods.
Every motion of every method gets its own policy, trained with PPO~\cite{schulman2017proximalpolicyoptimizationalgorithms} on 4096 parallel environments for 5000 iterations with the same seed.
A step stool is lower than the task's early-termination threshold of 0.25\,m on the height error of a body.
On the \nPhysStepPairs{} pairs with a stepping contact, this threshold is therefore lowered to 0.10\,m for the ankle of a foot during training, on the frames in which that foot stands on the object, and training runs for 12{,}500 iterations.
Evaluation keeps the default criteria, and these settings are the same for all methods.

\paragraph{Evaluation.}
All criteria were fixed before any result.
Each policy runs 32 environments over the whole motion from its first frame, with the start-up randomization of friction, center of mass and encoder bias, and we average the checkpoints at iterations 4000, 4500 and 5000, or at 10{,}000, 11{,}250 and 12{,}500 on the stepping pairs.
A run succeeds if the tracking never terminates.
A task contact holds in simulation if its chain presses on the object with at least 1\,N in at least 70\% of the contact's frames, frames after a fall counting as without contact.
A run completes the task if it succeeds and all its task contacts hold.
We use all \nPhysPairs{} pairs of the main test table, and a pair for which a method returns no motion counts as a failure with no contact held.
Success and task completion are means over the pairs, the contact rate is the mean over the six kinds of contact, and the tracking errors are measured on the \nPhysCommon{} pairs for which every method returns a motion.
The tracker and the setting of the stepping pairs were set up on training pairs.
\paragraph{Results per contact type.}
\Cref{tab:supp_physics_types} splits the task contacts by type and pools them over the \nPhysPairs{} pairs.
Our motions hold sitting and resting contacts far more often than those of any baseline, and ours has the highest rate on four of the six contact types.

\section{Limitations and failure cases}
\label{sec:supp_limit}
\begin{figure*}[t]
  \centering
  \includegraphics[width=\linewidth]{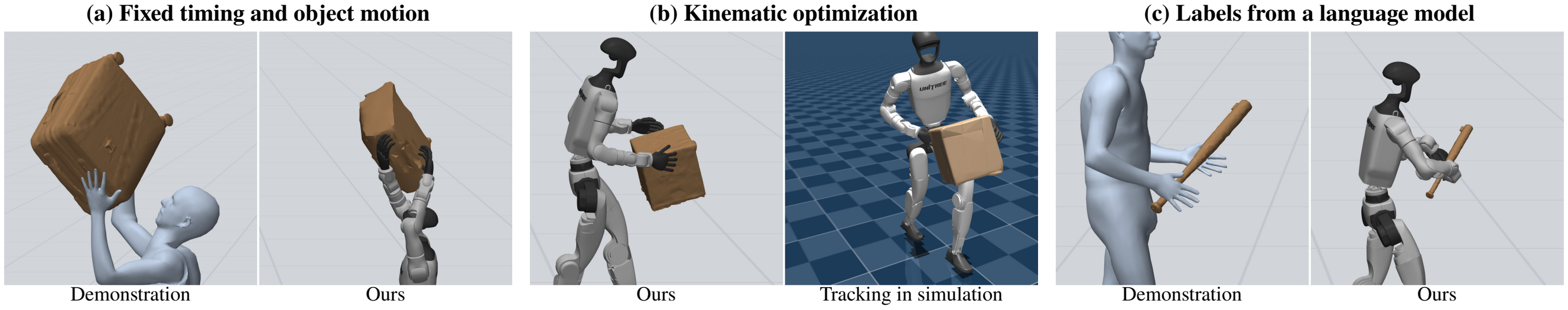}
  \caption{Failure cases, one for each limitation: (a) a contact beyond the reach of the robot's arm, (b) a contact that is held kinematically but intermittent under the tracking policy, and (c) a contact whose importance the language model underrates.}
  \label{fig:supp_fail}
\end{figure*}
Our method keeps the timing of the demonstration and the motion of the object, so the robot has to establish every contact within the person's time; where the robot's body cannot do so, the method releases a contact or inserts a generated transition, and it does not retime the interaction.
The optimization is kinematic with a quasi-static balance term, so forces and momentum are not modeled, and dynamic feasibility is tested afterwards by training tracking policies (\cref{sec:supp_physics}).
The function and importance of contacts and the functions of object parts come from language and vision--language models; a wrong label can release a contact that the task needs or keep one that it does not, and the corrections from the load analysis and function-aware verification remove only part of such errors.

\cref{fig:supp_fail} shows one case of each.
(a) The person lifts a box overhead. From shoulder to wrist the G1's arm measures 0.38\,m, against 0.43\,m for the person scaled to the robot's height, and the object follows the demonstrated trajectory: the target of the right hand lies beyond the arm's reach in 32\% of the contact's frames, by up to 10\,cm, and the contact is not held. Adapting the trajectory of the object to the reach of the robot would resolve such cases.
(b) The robot carries a large box. In the retargeted motion both hand contacts are held and achieve their function, but the tracking policy presses on the box with at least 1\,N in only 51\% and 61\% of the frames of the two hands, although it does not drop the box. Contact forces in the optimization, or feedback from the simulation, would address this.
(c) The person holds a bat with both hands. The language model labels the left hand as supporting, whereas the annotators mark it as necessary; the contact is held, but its function is not achieved. More votes, or a confirmation of uncertain labels, would reduce such errors.

\end{document}